\documentclass{article}
\usepackage{iclr2027_conference,times}

\usepackage{amsmath,amsfonts,bm}

\def\eqref#1{equation~\ref{#1}}

\def\1{\bm{1}}

\DeclareMathAlphabet{\mathsfit}{\encodingdefault}{\sfdefault}{m}{sl}
\SetMathAlphabet{\mathsfit}{bold}{\encodingdefault}{\sfdefault}{bx}{n}

\usepackage{amsmath,amssymb}
\usepackage{booktabs}
\usepackage[boxed]{algorithm}
\usepackage{algpseudocode}
\usepackage{graphicx}
\usepackage{microtype}
\usepackage{xcolor}
\usepackage{colortbl}
\usepackage{hyperref}
\usepackage{url}
\hypersetup{hidelinks}

\definecolor{cacheblue}{RGB}{40,120,181}
\definecolor{lightblue}{RGB}{231,241,248}
\definecolor{poseerror}{RGB}{168,55,47}
\definecolor{posematch}{RGB}{29,112,91}
\newcommand{\method}{\textsc{CausalCache}}

\newcommand{\cvar}{\operatorname{CVaR}}

\title{\centering \method: Aligning Computation\\
with Action in Diffusion Policies}

\author{\parbox[t]{\textwidth}{\centering
Qiang Zhou$^{1*}$, Han-Yi Lin$^{1}$, Jianing Deng$^{1}$, Pan Wang$^{1}$, Yunmei Liu$^{2}$,\\
Tianjin Huang$^{3}$, Qi Zhu$^{4}$, Jingtong Hu$^{1\dagger}$\\
\normalfont $^{1}$University of Pittsburgh\quad
$^{2}$University of Louisville\\
$^{3}$University of Exeter\quad
$^{4}$Northwestern University}}

\iclrfinalcopy
\newif\ifarxiv
\arxivtrue 

\begin{document}

\maketitle
\vspace{-4pt}
{\renewcommand{\thefootnote}{}\footnotetext{$^{*}$First author.\quad $^{\dagger}$Corresponding author.}}
\suppressfloats[t]

\begin{abstract}
Accelerating diffusion robot policies requires identifying computation that can be
reused without compromising control. Feature similarity offers a convenient signal,
but overlooks how approximation errors are transformed before they reach the robot:
the remaining denoising network can absorb or amplify a local perturbation, while
robot kinematics can turn similar joint-command errors into different end-effector
displacements and rotations. We therefore view cache allocation as preserving
task-space fidelity rather than matching intermediate features. We introduce
\method{}, a training-free framework that compiles cache policies from these
propagated task-space consequences.
Single-block interventions recompute the full network suffix, and an end-effector
pose (EE-Pose) objective measures the resulting position and orientation errors. A fixed-budget
compiler minimizes the tail risk of intervention costs, while conditional pair
refinement evaluates interacting changes in the context of the compiled policy.
Calibration requires neither policy retraining nor task-success labels; deployment
executes a frozen step--layer matrix with no online selection overhead.
On RoboTwin2, \method{} retains near-full task success with 76.7\% block reuse,
delivering 3.94$\times$ action-denoising and 2.83$\times$ complete-policy inference
speedups. Eight calibration episodes perform comparably to forty, while SmolVLA
experiments on a physical SO-101 demonstrate the advantage of task-space scoring
across three manipulation tasks. These results establish propagated action
consequences as a practical basis for allocating computation in diffusion robot
policies.
\end{abstract}

\begin{figure}[t]
\centering
\setlength{\abovecaptionskip}{7pt}
\setlength{\belowcaptionskip}{-14pt}
\includegraphics[width=\linewidth]{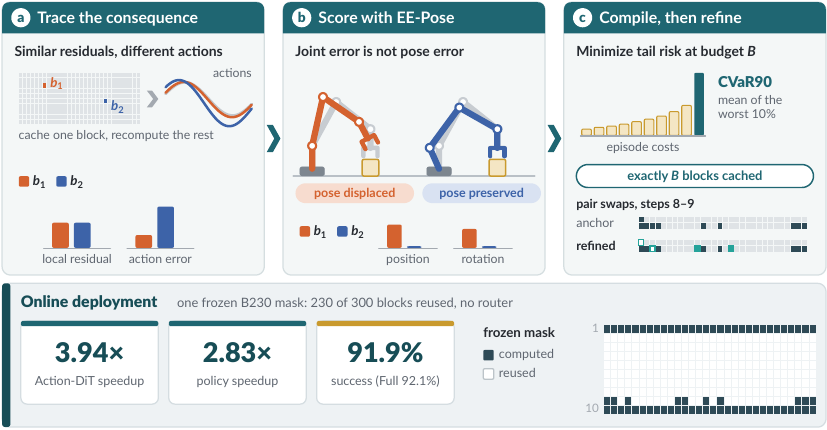}
\caption{\textbf{\method{} overview.}
\textbf{(a)} Blocks with similar local residuals ($b_1$, $b_2$) cause different action errors once the suffix is recomputed.
\textbf{(b)} Forward kinematics reverses their ranking.
\textbf{(c)} CVaR90 compilation and pair refinement (swaps in teal) yield one frozen mask.
Masks and numbers are measured at B230 (Table~\ref{tab:repeated-frontier}); the rest is schematic.}
\label{fig:overview}
\end{figure}

\section{Introduction}

Diffusion policies generate continuous robot actions through iterative denoising
\citep{chi2023diffusion,lipman2023flow,liu2023rectified,albergo2023stochastic}. Each action chunk evaluates the network
along two axes: denoising steps and transformer depth. A ten-step,
thirty-layer action diffusion transformer (Action-DiT) evaluates 300 blocks per
chunk; we call this uncached policy Full. Reusing computation, without retraining or
changing the sampler, speeds up deployment.

Feature caching exploits the similarity of intermediate representations across
denoising steps. Work on U-Nets, diffusion transformers, and robot policies has
established substantial reuse opportunities
\citep{ma2024deepcache,ma2024learningtocache,zou2025toca,ji2025bac}.
The central question, however, is not simply whether two features resemble one
another. It is \emph{whether replacing one computation changes the action that
matters to the robot}. Similarity is measured where an approximation is introduced;
control depends on what remains after the approximation has propagated.

We identify two transformations between a cache decision and its physical
consequence (Figure~\ref{fig:overview}(a,b)). First, subsequent layers and denoising
steps can absorb or amplify the local residual error. Second, forward kinematics
(FK) maps joint-command
error into end-effector displacement and rotation. These transformations make
cacheability both \emph{suffix-dependent} and \emph{geometry-dependent}. Two
equally sized feature perturbations can produce different final actions, and two
equally sized joint perturbations can produce different gripper poses. Measuring
final action error is therefore not enough: allocation must preserve end-effector
geometry.

Matched-budget experiments show stronger robustness from suffix-aware allocation
than local cosine selection. Geometry matters even at a fixed temporal schedule:
near the compression boundary, EE-Pose improves full-benchmark success by 5.6
points over action mean squared error (Action-MSE) allocation through a single layer exchange
(Appendix~\ref{app:pose-frontier-audit}). Broad temporal redundancy alone does
not determine which computations to retain; their \emph{propagated, task-space
consequences} do.

We introduce \method{}, a training-free framework that aligns computation with
action. It intervenes on one block, recomputes the
complete suffix, and scores end-effector pose discrepancy over the executed
action prefix. An exact-budget compiler minimizes conditional value at risk
(CVaR90: the worst-10\% episode average). Calibration uses Full-policy outputs on
saved rollout or demonstration observations, without success labels or retraining.
Only the initialization step is protected; later refreshes are allocated from data.

Joint reuse changes the context in which each block operates. We therefore
refine the compiled anchor through budget-neutral conditional swaps and exact
pair measurements (Figure~\ref{fig:overview}(c)), testing compensation or
interference before selecting a new mask under the same risk objective. This combines global causal
initialization with local, context-dependent refinement at fixed deployment cost.
Deployment reads a frozen mask without an online router.

Across five runs on RoboTwin2's 50 tasks, \method{} reuses 76.7\% of blocks at
91.9\% mean success, versus 92.1\% for Full, with 3.94$\times$ Action-DiT and
2.83$\times$ complete-policy inference speedups. Eight calibration episodes
perform comparably to forty, with singleton measurements reusable across budgets.
Physical SO-101 experiments with three SmolVLA policies show that EE-Pose
outperforms action-MSE allocation across all tested tasks and budgets.

Our contributions are threefold:
\begin{itemize}
\item \textbf{A consequence-based view of cacheability.} We connect network suffix
propagation and robot kinematics, and use finite interventions to score what a
cache decision changes at the policy output.
\item \textbf{Task-space cache compilation.} An executed-prefix EE-Pose objective,
an exact-budget CVaR compiler, and conditional pair refinement turn unlabeled
calibration data into frozen step--layer masks with no online selection overhead.
\item \textbf{Control and systems evidence.} Fast-WAM and SmolVLA demonstrate
efficient control in simulation and on hardware. Matched-budget ablations isolate
suffix scoring, geometry, and refinement; calibration studies establish data
efficiency and cross-task transfer.
\end{itemize}

\section{Related Work}

\paragraph{Diffusion policies and inference acceleration.}
Diffusion Policy couples action denoising with receding-horizon
control~\citep{chi2023diffusion}. Shortcut Models learn few-step
generation~\citep{frans2025shortcut}, while Fast-WAM removes test-time future-video
generation~\citep{yuan2026fastwam}. We instead reuse computation inside a frozen
action denoiser, preserving its conditioning, action horizon, and denoising schedule.

\paragraph{Feature caching and error propagation.}
DeepCache reuses high-level U-Net features~\citep{ma2024deepcache}; similar
savings arise in VLMs and LLMs~\citep{zhou2026perceive,lin2026greendynamix}.
Learning-to-Cache learns input-invariant,
timestep-dependent layer routes, while MD-DiT searches full, cached, and skipped
block configurations~\citep{ma2024learningtocache,shen2024mddit}. ToCa considers
token-level error propagation through attention-derived scores;
TeaCache predicts output changes from timestep-modulated inputs
\citep{zou2025toca,liu2024teacache}. The closest robotic precedent is
Block-wise Adaptive Caching (BAC)~\citep{ji2025bac}: its Adaptive Caching Scheduler
(ACS) optimizes feature similarity, and its Bubbling Union Algorithm (BUA)
coordinates upstream updates with downstream feed-forward networks (FFNs) to
mitigate caching-error propagation. We score complete-suffix action consequences
and use anchor-centered pair interventions to measure coupled cache decisions.

\paragraph{Task-space fidelity and tail-risk allocation.}
Operational-space control describes robot behavior in end-effector
coordinates~\citep{khatib1987operational}. EE-Pose brings this perspective to cache
selection through position and orientation errors after forward kinematics.
Critical Interval MSE emphasizes temporal criticality through interval selection
and action alignment~\citep{huang2026cimse}. We instead score same-input,
executed-prefix geometry. CVaR~\citep{rockafellar2000cvar} aggregates calibration
episode costs for exact-budget compilation, separating the choice of action metric
from tail-risk protection.

\section{CausalCache}
\label{sec:method}

\subsection{Overview and cache allocation}

\method{} compiles a static cache matrix in four offline stages
(Figure~\ref{fig:overview}): \emph{intervene} on individual blocks,
\emph{score} their final end-effector errors, \emph{allocate} a fixed cache
budget, and \emph{refine} the matrix through budget-preserving swaps.
Calibration uses saved observations from rollouts or demonstrations, with Full-policy
outputs as references and no task-success labels or policy training. The resulting
matrix is shared across deployment inputs; online inference only looks up whether
to compute a block or reuse its residual.

An Action-DiT has $N$ denoising steps and $L$ layers, indexed by
$b=(s,l)$ with $s=1,\ldots,N$ in execution order and $l=0,\ldots,L-1$.
Given hidden state $h_{s,l}$, denoising time $t_s$, and conditioning $c$,
the full layer map $F_l$ produces residual
$r_{s,l}=F_l(h_{s,l},t_s,c)-h_{s,l}$.
A binary mask $x\in\{0,1\}^{N\times L}$ chooses computation ($0$) or reuse ($1$):
\begin{equation}
 h_{s,l+1}=h_{s,l}+\begin{cases}
 r_{s,l}, & x_{s,l}=0,\\
 r_{\rho_l(s),l}, & x_{s,l}=1,
 \end{cases}
 \label{eq:reuse}
\end{equation}
where $\rho_l(s)<s$ is the last real evaluation of layer $l$. Only real
evaluation refreshes the stored residual. All scheduler steps remain unchanged.
For an exact budget of $B$ cached blocks, the feasible set is
\begin{equation}
 \mathcal X_B=\left\{x\in\{0,1\}^{N\times L}:
 \sum_{s,l}x_{s,l}=B,\quad x_{1,l}=0\ \forall l\right\}.
 \label{eq:budget}
\end{equation}
S1 initializes the caches; no later refresh interval is prescribed.
The reuse fraction is $B/(NL)$.
We write $x_b=x_{s,l}$ and use $S=\{b:x_b=1\}$ interchangeably with its indicator mask.

\subsection{Measuring suffix consequences}

A \emph{singleton intervention} caches one block. For saved input $z$
(observation, conditioning, and initial action noise), let $A^x(z)$ be the model-normalized action chunk
under mask $x$, and $A(z)=A^0(z)$ the Full reference. At each eligible block
$b\in\mathcal B=\{(s,l):s>1\}$, the prefix remains Full, so $\rho_l(s)=s-1$.
We reuse that step's residual and recompute the entire suffix: subsequent layers, scheduler updates,
and denoising steps. The resulting action is $A_b(z)=A^{\{b\}}(z)$, giving
\begin{equation}
 e_{z,b}=r_{s-1,l}-r_{s,l},\qquad \delta_b(z)=A_b(z)-A(z).
 \label{eq:localcacheerror}
\end{equation}
The first arrow in Figure~\ref{fig:joint-vs-ee-pose} follows the local residual
error $e_{z,b}$ through the Full suffix to its final action effect $\delta_b(z)$.
Both residuals come from the Full trace; inputs and noise remain identical across
interventions. With $N=10$ and $L=30$, this yields $(N-1)L=270$ measurements per input.

\subsection{Scoring task-space fidelity}

\begin{figure}[t]
 \centering
 {\small
 $\underbrace{e_{z,b}}_{\text{\scriptsize Residual error}}
   \xrightarrow{\text{\scriptsize Full suffix}}
   \underbrace{\delta_b(z)}_{\text{\scriptsize Action error}}
   \xrightarrow{\text{\scriptsize Decode}}
   \underbrace{\Delta q_{z,b}}_{\text{\scriptsize Joint error}}
   \xrightarrow{\text{\scriptsize FK}}
   \underbrace{\Delta\xi_{z,b}}_{\text{\scriptsize Pose error}}$\par}
 \vspace{4pt}
 \begin{minipage}[t]{0.32\linewidth}
  \centering\small
  \textbf{(a) Low joint MSE}\\[-1pt]
  \includegraphics[width=0.78\linewidth,trim=390bp 440bp 3450bp 1300bp,clip]{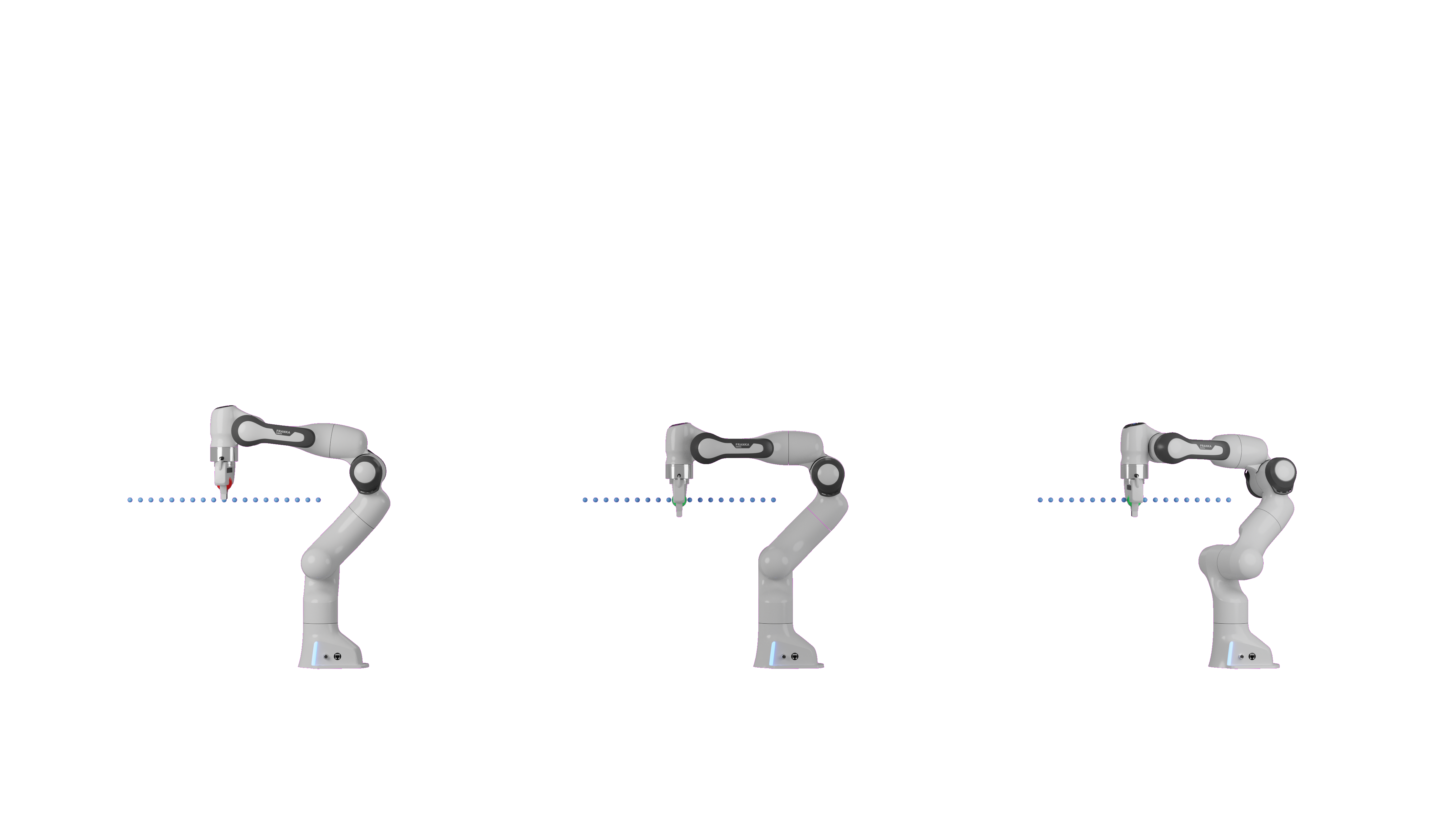}\\[-3pt]
  \textcolor{poseerror}{Grasp pose displaced}
 \end{minipage}\hfill
 \begin{minipage}[t]{0.32\linewidth}
  \centering\small
  \textbf{(b) Full reference}\\[-1pt]
  \includegraphics[width=0.78\linewidth,trim=1890bp 440bp 1950bp 1300bp,clip]{figures/causalcache_paper_figure_final_transparent.png}\\[-3pt]
  \textcolor{cacheblue}{Reference grasp pose}
 \end{minipage}\hfill
 \begin{minipage}[t]{0.32\linewidth}
  \centering\small
  \textbf{(c) Higher joint MSE}\\[-1pt]
  \includegraphics[width=0.78\linewidth,trim=3390bp 440bp 450bp 1300bp,clip]{figures/causalcache_paper_figure_final_transparent.png}\\[-3pt]
  \textcolor{posematch}{Grasp pose preserved}
 \end{minipage}
 \caption{\textbf{Joint similarity versus grasp-pose fidelity.}
 Conceptual comparison: (a) small joint error, displaced grasp;
 (b) Full reference; (c) larger compensating error, preserved grasp.}
 \label{fig:joint-vs-ee-pose}
\end{figure}

EE-Pose measures end-effector position and orientation errors; Action-MSE averages
squared differences over all normalized action channels, including grippers.
Figure~\ref{fig:joint-vs-ee-pose} contrasts small joint errors that displace the
grasp (a) with larger compensating changes that preserve it (c), relative to Full (b).
The Decode stage inverse-normalizes arm commands; $\Delta q_{z,b}$ denotes their
intervened-minus-Full difference. We apply forward kinematics (FK) separately to
Full and masked joint commands before comparing their poses. For command $k$ and
arm $a=1,2$, $p_{k,a}^x\in\mathbb R^3$ and $R_{k,a}^x\in\mathrm{SO}(3)$ denote tool
center point (TCP) position and rotation matrix, with unsuperscripted Full references.
We score only the $H_z$ commands executed by Full, including termination truncation:
\par\noindent
\begin{minipage}{0.49\linewidth}
\begin{equation}
 D_z^p(x)=\frac{1}{6H_z}\sum_{k=1}^{H_z}\sum_{a=1}^2
                 \|p_{k,a}^x-p_{k,a}\|_2^2,
 \label{eq:tcpmetric}
\end{equation}
\end{minipage}\hfill
\begin{minipage}{0.49\linewidth}
\begin{equation}
 D_z^R(x)=\frac{1}{2H_z}\sum_{k=1}^{H_z}\sum_{a=1}^2
                 \theta(R_{k,a}^{\top}R_{k,a}^x)^2,
 \label{eq:eerotation}
\end{equation}
\end{minipage}
\begin{equation}
 D_z^{\mathrm{pose}}(x)=\frac12\left(D_z^p(x)/s_p+D_z^R(x)/s_R\right).
 \label{eq:eepose}
\end{equation}
The factors $6H_z$ and $2H_z$ average three position coordinates and one squared
geodesic angle $\theta$ (radians) per arm and command, respectively. Position and
rotation scales $s_p,s_R>0$ are mean episode-level singleton energies over calibration
episodes and blocks, fixed across masks (Appendix~\ref{app:pose-normalization}).
TCP position uses $D_z^p(x)$ alone; EE-Pose adds orientation but not gripper aperture.

For episode $e$ with chunks $\mathcal Z_e$, averaging over executed commands gives
the measured mask loss and singleton cost:
\begin{equation}
 \ell_e(x)=\frac{\sum_{z\in\mathcal Z_e}H_zD_z^{\mathrm{pose}}(x)}
                   {\sum_{z\in\mathcal Z_e}H_z},\qquad
 c_b(e)=\ell_e(\{b\}).
 \label{eq:episodepose}
\end{equation}
\begin{samepage}
\paragraph{Why local similarity is insufficient.}
The top row of Figure~\ref{fig:joint-vs-ee-pose} composes suffix propagation,
decoding, and FK. Let $M_{z,b}$ be this map's Jacobian at Full and
$\Delta\xi_{z,b}$ the stacked position and local rotation changes over the
executed prefix. With $W$ the positive diagonal weights implementing EE-Pose
scaling and averaging, define
$\|v\|_W^2=v^\top Wv$ for a pose vector $v$. Locally,
\begin{equation}
 \|\Delta\xi_{z,b}\|_W^2\approx e_{z,b}^{\top}G_{z,b}e_{z,b},\qquad
 G_{z,b}=M_{z,b}^{\top}WM_{z,b}\succeq0.
 \label{eq:pullback}
\end{equation}
Thus $G_{z,b}$ is positive semidefinite, and its largest eigenvalue
$\lambda_{\max}(G_{z,b})$ bounds the quadratic error:
\begin{equation}
 0\le e_{z,b}^{\top}G_{z,b}e_{z,b}
 \le\lambda_{\max}(G_{z,b})\|e_{z,b}\|_2^2.
 \label{eq:consequence-bound}
\end{equation}
Equal local error norms can therefore yield different pose errors, depending
on the gain and sensitive directions of $G_{z,b}$. Local cosine does not
measure these suffix- and configuration-dependent effects. This analysis
motivates our score; the compiler evaluates the nonlinear suffix and FK
directly, without computing Jacobians. The expansion and proof appear in
Appendix~\ref{app:metric-geometry}.
\end{samepage}

\subsection{Risk-aware mask compilation}

With $m$ equally weighted calibration episodes, the initial compiled mask
$x^\star$ minimizes the tail risk of summed singleton costs:
\begin{equation}
 C_e(x)=\sum_{b\in\mathcal B}c_b(e)x_b,\qquad
 x^\star=\arg\min_{x\in\mathcal X_B}\cvar_{\alpha}\{C_e(x)\}_{e=1}^{m}.
 \label{eq:mip}
\end{equation}
Conditional value-at-risk (CVaR) at $\alpha=0.9$ averages the worst 10\% of
episode costs, after summing blocks within each episode.
HiGHS solves the resulting mixed-integer linear program; its standard CVaR
formulation appears in Appendix~\ref{app:cvar-program}.
Complete-mask replay instead applies the same CVaR to measured losses
$\ell_e(x)$, replacing the singleton approximation $C_e(x)$.

\subsection{Conditional interaction refinement}
\label{sec:local-refinement}

Refinement reallocates computation around the compiled mask while keeping its
budget fixed.
Let $S$ be the cache set of $x^\star$, our \emph{anchor}.
A budget-neutral swap $i=(a_i\!\rightarrow\!b_i)$ restores
$a_i\in S$ to real computation and caches $b_i\in\mathcal B\setminus S$, giving
$S_i=(S\setminus\{a_i\})\cup\{b_i\}$ with $|S_i|=B$.
Compatible swaps have disjoint endpoints; $S_{ij}$ applies both.

We propose swaps using singleton costs and replay the anchor, singles, and pairs
with fixed calibration inputs, noise, and pose scales.
\emph{Conditional} selects the anchor or one measured swap;
\emph{Additive} also predicts two-swap actions by summing measured single-swap
action changes:
\begin{equation}
 \widehat A_{ij}^{\mathrm{add}}(z)
 = A^{S_i}(z)+A^{S_j}(z)-A^S(z).
 \label{eq:additive-action}
\end{equation}
\emph{Exact Pair} replaces this prediction with the replayed action
$A^{S_{ij}}(z)$, capturing compensation or interference between swaps.
Both pair variants also admit the anchor and single swaps.
Candidate actions pass through inverse normalization and nonlinear FK before
episode-level EE-Pose CVaR90 scoring; each variant selects the lowest-risk mask.
The complete method uses Exact Pair; Conditional and Additive are ablations.
Appendix~\ref{app:interaction-diagnostics} details interaction diagnostics and
proposal enumeration.

Deployment uses the frozen mask without an online selector;
Algorithm~\ref{alg:causalcache} summarizes the complete procedure.

\section{Experiments}
\label{sec:experiments}

We first evaluate the control--latency trade-off in simulation and transfer
to a physical robot, then isolate the contributions of suffix scoring,
task-space geometry, and conditional refinement. Finally, we examine the
compiled structure and the calibration required to obtain it.

\subsection{Evaluation setup}
\label{sec:simulation-setup}

\paragraph{Policies and benchmark.}
Released Fast-WAM checkpoints~\citep{yuan2026fastwam} use ten steps and thirty
Action-DiT layers. RoboTwin2~\citep{chen2025robotwin2} comprises 50 tasks, two
conditions (clean/randomized), and ten episodes per task-condition (1,000 per mask).
SO-101 evaluation uses SmolVLA (Section~\ref{sec:real-world}); its action expert
is the corresponding action-denoising module.

\paragraph{Calibration.}
All 270 RoboTwin2 singleton candidates share 777 chunks from 40 episodes:
four tasks, two conditions, and five fresh-seed episodes per task-condition,
without success filtering. Our primary masks protect only S1 and transfer to
all 50 tasks, including 46 absent from calibration.

\paragraph{Baselines.}
Low NFE=6 sets the number of function evaluations (NFE) to six fully computed
steps without cache reuse. Uniform shares a
periodic refresh schedule across layers; LocalCos compiles a static
step--layer mask from adjacent-step residual similarity. BAC~\citep{ji2025bac}
optimizes feature-similarity schedules per submodule with ACS and coordinates
attention--FFN refreshes with BUA. TeaCache~\citep{liu2024teacache} accumulates
predicted feature changes from timestep-modulated inputs to trigger online
refreshes.
In contrast, \method{} scores suffix-propagated action consequences offline.
Appendix~\ref{app:evaluation-settings} details the configurations.

\paragraph{Controls and reporting.}
Comparisons fix checkpoints, conditioning, and execution horizons;
paired rollouts share initial states, instructions, and random-number-generator (RNG)
states. Caching retains ten denoising steps. We measure Action-DiT and
complete-policy inference latency on a single NVIDIA RTX 4090, excluding
simulation and rendering. Success averages tasks and scene conditions equally;
core frontier and refinement results are five-run means.
Appendix~\ref{app:repeated-frontier} details supplementary evaluations and timing.

\subsection{Simulation: control--latency trade-off}
\label{sec:simulation}
\label{sec:poseresults}

In the main frontier, \method{} (Ours) denotes EE-Pose/CVaR90 compilation
followed by Exact Pair refinement (Section~\ref{sec:local-refinement}).
Across five runs, \method{} reaches 92.0\% success at B210 and 91.9\% at B230,
against 92.1\% for Full (Table~\ref{tab:repeated-frontier}). B230 reuses 76.7\%
of Action-DiT blocks, reducing module latency from 330.9 to 83.9\,ms
(3.94$\times$) and complete policy latency from 382.8 to 135.5\,ms
(2.83$\times$), with a 0.2-point success difference from Full.

\begin{table}[htbp]
\centering\small
\setlength{\tabcolsep}{4pt}
\caption{\textbf{RoboTwin2 success (\%) and inference latency.}
DiT and Policy denote Action-DiT and complete policy inference.}
\label{tab:repeated-frontier}
\begin{tabular}{lrrrrrr}
\toprule
Method & Clean & Random & Mean & Cache (\%) & DiT (ms) & Policy (ms)\\
\midrule
Full & 93.0 & 91.2 & 92.1 & 0.00 & 330.9 & 382.8\\
\midrule
LocalCos B180 & 77.4 & 75.4 & 76.4 & 60.00 & 151.7 & 202.0\\
Low NFE=6 & 90.0 & 89.6 & 89.8 & 0.00 & 198.8 & 249.0\\
Uniform & 91.0 & 89.2 & 90.1 & 60.00 & 140.6 & 193.0\\
TeaCache & 90.2 & 90.4 & 90.3 & 70.24 & 101.0 & 152.9\\
LocalCos B150 & 90.8 & 91.2 & 91.0 & 50.00 & 189.2 & 239.4\\
BAC & 91.8 & 91.0 & 91.4 & 60.00 & 140.8 & 192.8\\
LocalCos B120 & 92.2 & 91.0 & 91.6 & 40.00 & 222.3 & 271.9\\
\midrule
\textbf{\method{} B245} & 78.6 & 76.8 & 77.7 & 81.67 & 66.2 & 117.7\\
\textbf{\method{} B242} & 90.2 & 89.0 & 89.6 & 80.67 & 69.8 & 121.3\\
\textbf{\method{} B240} & 92.2 & 89.6 & 90.9 & 80.00 & 72.1 & 123.6\\
\textbf{\method{} B230} & 92.8 & 91.0 & \textbf{91.9} & 76.67 & 83.9 & 135.5\\
\textbf{\method{} B210} & 92.8 & 91.2 & \textbf{92.0} & 70.00 & 107.8 & 159.5\\
\bottomrule
\end{tabular}
\end{table}

\noindent
\begin{minipage}[t]{0.49\linewidth}
\vspace{0pt}
\textbf{Pareto advantage.}
At B230, \method{} improves mean success over BAC by 0.5 points with 40.4\%
lower Action-DiT latency, and over TeaCache by 1.6 points with 16.9\% lower
latency. It also exceeds every other accelerated baseline shown in both
success and speed (Table~\ref{tab:repeated-frontier}). Together with Full,
\method{} forms the empirical Pareto frontier
(Figure~\ref{fig:action-dit-pareto}). B240 extends the frontier toward faster
inference; the steep B242--B245 segment marks the loss of control quality near
the reuse limit. Consequence-based allocation thus reduces computation at
high success without changing the denoising schedule or adding an online selector.
On Franka Kitchen, \method{} stays within two points of Full at 7.5\%
decoder compute, versus 21.6\% for BAC (Appendix~\ref{app:dp-kitchen}).
\end{minipage}\hfill
\begin{minipage}[t]{0.48\linewidth}
\vspace{0pt}
\makeatletter\def\@captype{figure}\makeatother
\centering
\setlength{\abovecaptionskip}{3pt}
\includegraphics[width=\linewidth]{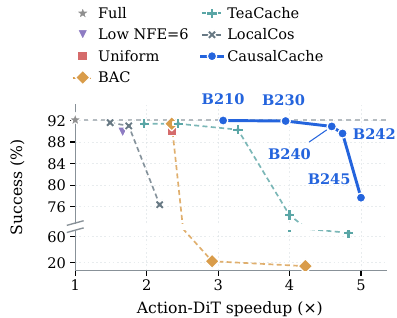}
\caption{\textbf{RoboTwin2 Pareto frontier.} Added BAC and TeaCache
points: Table~\ref{tab:frontier-points}.}
\label{fig:action-dit-pareto}

\end{minipage}
\par

\subsection{Real-world transfer}
\label{sec:real-world}

\noindent
\begin{minipage}[t]{0.30\linewidth}
\vspace{0pt}
\makeatletter\def\@captype{figure}\makeatother
\centering
\setlength{\abovecaptionskip}{4pt}
\includegraphics[width=\linewidth]{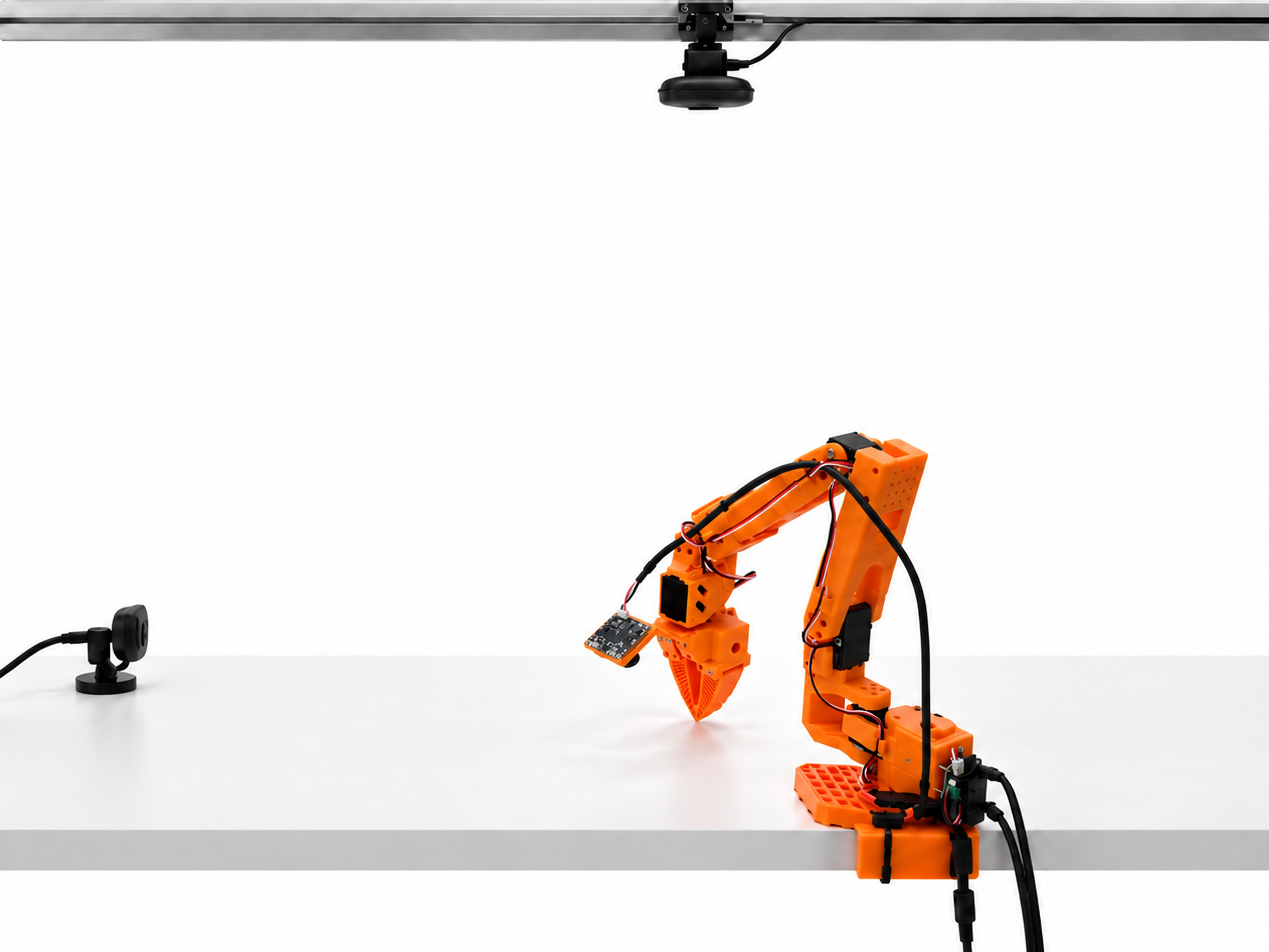}
\caption{\textbf{SO-101 setup.}}
\label{fig:so101-setup}

\end{minipage}\hfill
\begin{minipage}[t]{0.67\linewidth}
\vspace{0pt}
\textbf{Platform and protocol.}
We evaluate three task-specific SmolVLA~\citep{shukor2025smolvla} policies on
a three-camera SO-101 (Figure~\ref{fig:so101-setup}). Policies are fine-tuned
for 20,000 steps with batch size 32, then frozen. Each $10\times16$ cache
matrix uses eight demonstration episodes without success labels, protects
only S1, and uses no refinement. Full, Action-MSE, and EE-Pose share the
checkpoint, cameras, instruction, and execution horizon. Fifty trials per
task and configuration give 1,350 physical trials; Appendix~\ref{app:so101-settings}
details the protocol.
\end{minipage}
\par

\begin{table}[htbp]
\centering\small
\caption{\textbf{SO-101 success (\%) and action-expert speedup relative to Full.}}
\label{tab:so101-success}
\newsavebox{\soSuccessTable}
\sbox{\soSuccessTable}{%
  \setlength{\linewidth}{0.65\linewidth}%
  \centering\small%
\setlength{\tabcolsep}{1.5pt}%
\renewcommand{\arraystretch}{1.12}%
\begin{tabular*}{\linewidth}{@{\extracolsep{\fill}}ccccccc@{}}
\toprule
Method & Reuse & \shortstack[c]{Pick-\\place} & \shortstack[c]{T\\placement} & Stacking & Mean & \shortstack[c]{Expert\\speedup}\\
\midrule
Full & 0\% & 82 & 82 & 78 & 80.7 & 1.00$\times$\\
\midrule
Action-MSE B40 & 25\% & 72 & 72 & 68 & 70.7 & 1.29$\times$\\
EE-Pose B40 & 25\% & \textbf{82} & \textbf{82} & \textbf{76} & \textbf{80.0} & 1.28$\times$\\
\midrule
Action-MSE B60 & 37.5\% & 70 & 70 & 64 & 68.0 & 1.51$\times$\\
EE-Pose B60 & 37.5\% & \textbf{76} & \textbf{76} & \textbf{72} & \textbf{74.7} & 1.49$\times$\\
\midrule
Action-MSE B80 & 50\% & 64 & 66 & 60 & 63.3 & 1.84$\times$\\
EE-Pose B80 & 50\% & \textbf{72} & \textbf{74} & \textbf{70} & \textbf{72.0} & 1.83$\times$\\
\midrule
Action-MSE B90 & 56.25\% & 62 & 62 & 54 & 59.3 & 2.07$\times$\\
EE-Pose B90 & 56.25\% & \textbf{66} & \textbf{70} & \textbf{64} & \textbf{66.7} & 2.07$\times$\\
\bottomrule
\end{tabular*}
  \unskip
}
\newlength{\soSuccessTableHeight}
\setlength{\soSuccessTableHeight}{\dimexpr\ht\soSuccessTable+\dp\soSuccessTable\relax}
\begin{minipage}[t]{0.32\linewidth}
\vspace{0pt}
\centering\small
\newlength{\soTaskTextWidth}
\setlength{\soTaskTextWidth}{\dimexpr\linewidth-43pt\relax}
\newlength{\soTaskRowHeight}
\setlength{\soTaskRowHeight}{40pt}
\newcommand{\soTaskRow}[3]{%
  \begin{minipage}[c][\soTaskRowHeight][c]{41pt}
    \centering
    \includegraphics[width=\linewidth,height=\soTaskRowHeight,keepaspectratio]{#1}
  \end{minipage}&%
  \begin{minipage}[c][\soTaskRowHeight][c]{\soTaskTextWidth}
    \raggedright\textbf{#2}\par
    #3
  \end{minipage}\\%
}
\newcommand{\soTaskGrid}{%
  \begin{tabular}{@{}c@{\hspace{2pt}}l@{}}
  \toprule
  \multicolumn{2}{@{}l@{}}{\textbf{Task completion}}\\
  \midrule
  \soTaskRow{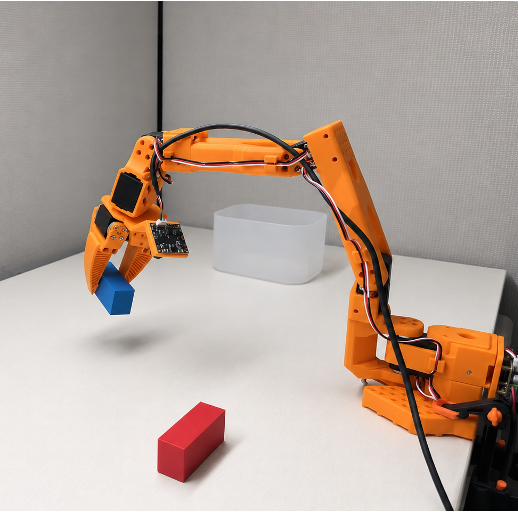}{Pick-place}{Grasp and place blue in the box, then repeat for red.}
  \midrule
  \soTaskRow{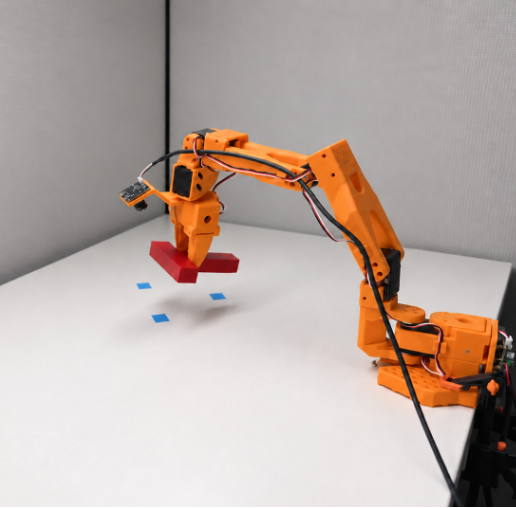}{T placement}{Grasp and place the T in its prescribed orientation.}
  \midrule
  \soTaskRow{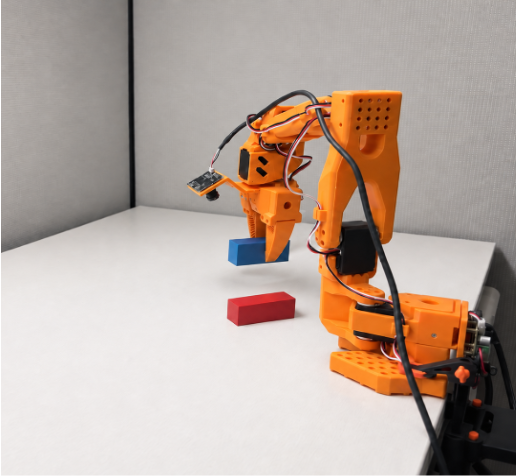}{Stacking}{Stack blue on red; it must stay stable after release.}
  \bottomrule
  \end{tabular}%
}
\newsavebox{\soTaskMeasure}
\sbox{\soTaskMeasure}{\soTaskGrid}
\addtolength{\soTaskRowHeight}{\dimexpr(\soSuccessTableHeight-\ht\soTaskMeasure-\dp\soTaskMeasure)/3\relax}
\sbox{\soTaskMeasure}{\soTaskGrid}
\usebox{\soTaskMeasure}

\end{minipage}\hfill
\begin{minipage}[t]{0.65\linewidth}
\vspace{0pt}
\usebox{\soSuccessTable}
\end{minipage}
\end{table}

\paragraph{Physical task completion.}
EE-Pose reaches 80.0\% mean success at 25\% reuse, within 0.7 points of
Full, and outperforms Action-MSE on every task at all four budgets
(Table~\ref{tab:so101-success}), by 8.0 points pooled over budgets (73.3\% vs.\ 65.3\%;
95\% CI $[2.8, 13.2]$; stratified $p=0.003$). Appendix Figure~\ref{fig:so101-stacking-case}
illustrates improved stacking alignment with EE-Pose compared with Action-MSE.

\paragraph{Inference efficiency.}
At B80, EE-Pose delivers 1.83$\times$ action-expert and 1.57$\times$
complete-model speedup on RTX 3090 (Appendix Table~\ref{tab:so101-timing-detail}).
Compared with Action-MSE's 1.84$\times$ expert speedup, it gains 8.7 success
points at essentially the same inference cost. These matched-cost gains
support geometry-aware compilation beyond Fast-WAM, on a different policy
architecture and physical robot.

\subsection{Component ablations}
\label{sec:component-ablations}

We isolate the contributions of suffix scoring, task-space geometry, and conditional refinement.

\subsubsection{Consequence over similarity}
\label{sec:suffix-results}

To isolate suffix scoring from the complete method
(Table~\ref{tab:repeated-frontier}), we compare LocalCos and Causal Unary at matched
budgets, without EE-Pose or refinement.
LocalCos ranks adjacent-step residual similarity; Causal Unary caches one block,
recomputes the full suffix, and scores final action discrepancy. Success improves
from 76.4\% to 91.1\% at B180 and from 28.9\% to 91.4\% at B200.

The gap grows from 14.7 to 62.5 points as reuse increases, while Causal Unary
maintains approximately 91\% success. This pattern is consistent with the
suffix-propagation component of
Equations~\ref{eq:pullback}--\ref{eq:consequence-bound}: local perturbations can be
attenuated or amplified depending on their direction and the remaining
computation. Measuring these propagated consequences provides a strong
allocation principle before adding the task-space geometry examined next.

\subsubsection{Task-space fidelity and tail risk}
\label{sec:geometry-results}

\noindent
\begin{minipage}[t]{0.41\linewidth}
\vspace{0pt}
\textbf{Position, orientation, and risk.}
With CVaR90 fixed, mean success rises from 63.33\% with Action-MSE to
65.83\% with TCP position and 74.17\% with EE-Pose
(Table~\ref{tab:pose-multibudget}), an 8.33-point gain over position alone.
For EE-Pose, CVaR90 adds 2.33 points over Mean aggregation (71.83\%).
The gains reflect task geometry: on bottle disposal, adding orientation raises
success from 41\% to 68\%. Turning a switch uses a closed gripper to push,
so position and pose obtain similar success (68\% and 69\%).
\end{minipage}\hfill
\begin{minipage}[t]{0.56\linewidth}
\vspace{0pt}
\makeatletter\def\@captype{table}\makeatother
\centering\small
\setlength{\abovecaptionskip}{0pt}
\setlength{\belowcaptionskip}{4pt}
\setlength{\tabcolsep}{2pt}
\caption{Success (\%) on the six hardest RoboTwin2 tasks, averaged across
five cache budgets. All objectives use CVaR90 except EE-Pose Mean.}
\label{tab:pose-multibudget}
\begin{tabular*}{\linewidth}{@{\extracolsep{\fill}}lrrrr@{}}
\toprule
Task & \shortstack[r]{Action\\MSE} & \shortstack[r]{TCP\\position} & \shortstack[r]{EE-Pose\\Mean} & \shortstack[r]{EE-Pose\\CVaR90}\\
\midrule
Hanging mug & 37 & \textbf{52} & 50 & 51\\
Turn switch & \textbf{78} & 68 & 69 & 69\\
Place can in basket & 68 & 77 & 83 & \textbf{87}\\
Pick diverse bottles & 72 & 83 & 88 & \textbf{92}\\
Put bottles in dustbin & 54 & 41 & 64 & \textbf{68}\\
Place mouse pad & 71 & 74 & 77 & \textbf{78}\\
\midrule
\textbf{Mean} & 63.33 & 65.83 & 71.83 & \textbf{74.17}\\
\bottomrule
\end{tabular*}

\end{minipage}
\par

The EE-Pose advantage over Action-MSE also holds on SO-101 with SmolVLA
(Section~\ref{sec:real-world}; Table~\ref{tab:so101-success}), extending task-space
scoring to physical control.

\subsubsection{Conditional interaction refinement}
\label{sec:refinement-results}

\noindent
\begin{minipage}[t]{0.49\linewidth}
\vspace{0pt}
\textbf{Refine in the deployed context.}
Across five runs on all 50 RoboTwin2 tasks, Conditional and Exact Pair both
improve mean success from 91.3\% to 92.0\% at B210 and from 91.1\% to 91.9\% at B230
(Table~\ref{tab:ee-local-refinement}), without additional deployment
computation. At B240/B242/B245, both match the anchor's mean success.
Conditional refinement thus improves practical operating points while
maintaining success at the higher reuse levels reported here.
\end{minipage}\hfill
\begin{minipage}[t]{0.48\linewidth}
\vspace{0pt}
\makeatletter\def\@captype{table}\makeatother
\centering\small
\setlength{\abovecaptionskip}{0pt}
\setlength{\belowcaptionskip}{4pt}
\setlength{\tabcolsep}{2.5pt}
\caption{\textbf{Conditional refinement.} Success (\%) and mean loss interaction.}
\label{tab:ee-local-refinement}
\begin{tabular*}{\linewidth}{@{\extracolsep{\fill}}lrrrr@{}}
\toprule
Budget & Anchor & Conditional & Exact Pair & $\mathbb E[h_{ij}]$\\
\midrule
B210 & 91.3 & \textbf{92.0} & \textbf{92.0} & $-0.009$\\
B230 & 91.1 & \textbf{91.9} & \textbf{91.9} & $-0.017$\\
B240 & 90.9 & 90.9 & 90.9 & $+1.556$\\
B242 & 89.6 & 89.6 & 89.6 & $+1.534$\\
B245 & 77.7 & 77.7 & 77.7 & $+1.158$\\
\bottomrule
\end{tabular*}

\end{minipage}
\par

\paragraph{From compensation to interference.}
For two budget-neutral swaps $i$ and $j$, $h_{ij}$ measures how much more or
less EE-Pose error they produce together than predicted by adding their
separate changes to the anchor (Equation~\ref{eq:lossinteraction}).
Negative $h_{ij}$ means less error than predicted (compensation); positive
$h_{ij}$ means more (interference). The small negative means at B210/B230
and positive means at the higher budgets in Table~\ref{tab:ee-local-refinement}
motivate selective joint updates. Exact Pair selects by measured full-mask
CVaR90, not the sign of $h_{ij}$, and retains the anchor as a candidate.
This uses joint measurements to test promising changes before committing
them to the deployed mask
(Appendix~\ref{app:ee-local-interactions}).

\subsection{Calibration efficiency and transfer}
\label{sec:calibration-results}

\noindent
\begin{minipage}[t]{0.49\linewidth}
\vspace{0pt}
\textbf{Budget-reusable calibration.}
Singleton measurements are reused across budgets; only allocation is re-solved.

Figure~\ref{fig:pose-calibration-size} shows 50-task means and min--max ranges
across calibration draws at a fixed evaluation budget. Eight episodes achieve
91.70\%, only 0.02 points below forty with 80\% fewer trajectories. The early
plateau supports identifying useful reuse structure from few episodes,
without relearning the policy.
\end{minipage}\hfill
\begin{minipage}[t]{0.48\linewidth}
\vspace{0pt}
\makeatletter\def\@captype{figure}\makeatother
\centering
\includegraphics[width=\linewidth]{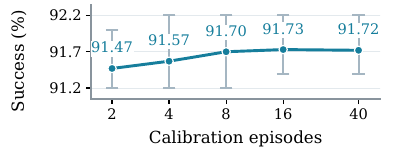}
\setlength{\abovecaptionskip}{3pt}
\caption{\textbf{Calibration data efficiency.}}
\label{fig:pose-calibration-size}

\end{minipage}
\par

\paragraph{Transfer beyond calibration tasks.}
On the 46 task identities absent from calibration, EE-Pose B245 achieves
79.78\% versus 74.89\% for action MSE, a 4.89-point gain with paired bootstrap
95\% interval $[1.63,8.26]$. One compiled matrix serves multiple tasks without
task-specific recompilation; Appendix~\ref{app:calibration-cost} reports
one-time setup costs and deployment amortization.

\section{Analysis and Discussion}
\label{sec:analysis-discussion}

\begin{figure}[t]
\centering
\includegraphics[width=\linewidth]{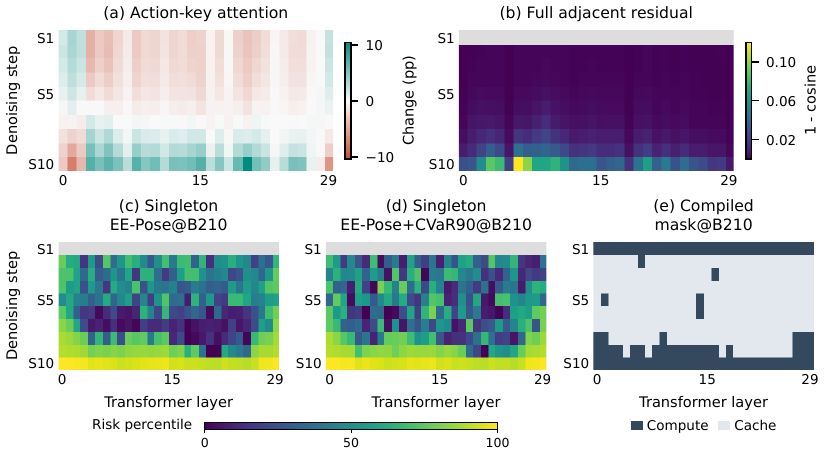}
\caption{\textbf{Attention, sensitivity, and compiled allocation.}
\textbf{(a)} Layer-centered action-key attention (percentage points).
\textbf{(b)} Adjacent Full residual distance ($1-\cos$).
\textbf{(c,d)} Mean/CVaR90 singleton EE-Pose risk percentiles.
\textbf{(e)} B210 mask: dark computes, light reuses.
Gray: unmeasured S1 in (b--d).}
\label{fig:aligned-allocation}
\vspace{-4pt}
\end{figure}

\paragraph{From conditioning to action refinement.}
Figure~\ref{fig:aligned-allocation}(a) subtracts each layer's across-step mean
attention mass. Video- and action-key attention masses sum to one, making their
centered trends exact opposites. With fixed video keys, attention
shifts toward action keys in later steps; stable early residuals and stronger
late changes (b) support a conditioning--refinement transition, paralleling
T-GATE~\citep{liu2025tgate}. Attention alone does not determine output
impact~\citep{kobayashi2020attention}; suffix interventions resolve which blocks
to preserve. The B210 mask (e) allocates 55 of its 60 computed blocks beyond S1
to S8--S10, retaining five earlier refreshes. Full S10 computation emerges
without terminal protection or a reuse-streak limit: broad temporal redundancy
coexists with selective layer protection.

\paragraph{Preserving consequences rather than features.}
Equal joint errors can induce different pose errors, while coordinated changes
can compensate (Equation~\ref{eq:pullback}). Panels (c,d) rank mean and CVaR90 costs
separately across the 270 eligible blocks; higher percentiles indicate larger costs.
Both highlight late-stage sensitivity but differ in block priorities (rank correlation
0.777): CVaR emphasizes large worst-episode costs.
\emph{EE-Pose determines what to preserve; CVaR determines how strongly to
protect the tail.} Beyond these per-block diagnostics, the compiler optimizes
CVaR of episode-level cost sums (Equation~\ref{eq:mip}), while conditional and
pair interventions test refinements in context
(Section~\ref{sec:refinement-results}). This aligns approximation with
downstream use~\citep{donti2017task,grimm2020value}: across robots, the transferable
principle is consequence-based allocation, with contact forces and gripper timing
as natural extensions of the protected quantities.

\section{Conclusion}

\method{} aligns computation with robot action by tracing cache errors through
the network suffix and robot kinematics. EE-Pose scoring, fixed-budget CVaR
compilation, and conditional pair refinement turn these measurements into a
static cache policy, requiring neither retraining nor online selection.
Experiments on RoboTwin2 and physical SO-101 manipulation demonstrate strong
speed--success trade-offs across Fast-WAM and SmolVLA, while calibration studies
show that few episodes suffice to identify useful reuse structure.
Efficient robot inference should preserve the geometry of the action, not every
intermediate feature.

\clearpage
\bibliography{iclr2027_conference}
\bibliographystyle{iclr2027_conference}

\clearpage
\appendix

\section{Geometry and Compilation Procedure}
\label{app:metric-geometry}

\paragraph{Local consequence metric.}
Fix the observation and initial noise, and let $f(v)$ denote the final normalized
action after injecting a residual perturbation $v$ at block $b$. Let $k(q)$ be
the end-effector pose expressed locally using translation and a rotation-vector
chart around the Full pose. Assume both maps are twice continuously
differentiable in the neighborhood considered. Write $q=Uf(v)+q_0$, where
$U$ selects arm coordinates and applies inverse-normalization scales, and $q_0$
is the corresponding affine offset. Let $J_f=Df(0)$ and
$J_k=Dk(Uf(0)+q_0)$ be the two Jacobians at Full. Taylor expansion gives
\begin{equation}
 f(v)-f(0)=J_f v+O(\|v\|^2),\qquad
 k(Uf(v)+q_0)-k(Uf(0)+q_0)=J_k UJ_f v+O(\|v\|^2).
\end{equation}
Here $O(\|v\|^j)$ denotes a remainder of order $j$ in perturbation magnitude.
In the main-text notation, the first-order propagation is
\begin{equation}
 \delta_b(z)\approx J_f e_{z,b},\qquad
 \Delta\xi_{z,b}\approx M_{z,b}e_{z,b},\qquad M_{z,b}=J_k UJ_f.
 \label{eq:kinematiclinearization}
\end{equation}
The composed Jacobian $M_{z,b}$ therefore includes the denoising suffix,
inverse action normalization, and robot kinematics.
For a positive diagonal component-weight matrix $W$, define
$\|w\|_W^2=w^\top Ww$ for any pose-change vector $w$. Squaring yields
\begin{equation}
 D_{\mathrm{pose}}(v)=v^\top G_{z,b}v+O(\|v\|^3),\qquad
 G_{z,b}=J_f^\top U^\top J_k^\top WJ_k UJ_f\succeq0.
 \label{eq:pullback-expansion}
\end{equation}
Here $D_{\mathrm{pose}}(v)$ is the local pose energy caused by $v$;
$\succeq0$ denotes positive semidefiniteness. Indeed,
$G_{z,b}=M^\top WM$ with $M=J_k UJ_f$.
This is the composed Jacobian $M_{z,b}$ from the main text. To prove
Equation~\ref{eq:consequence-bound}, expand $v=\sum_j a_j u_j$ in an
orthonormal eigenbasis $u_j$ of $G_{z,b}$, with eigenvalues $\lambda_j\ge0$
and coefficients $a_j=u_j^\top v$. Then
\begin{equation}
 0\le v^\top G_{z,b}v=\sum_j\lambda_j a_j^2
 \le\lambda_{\max}(G_{z,b})\sum_j a_j^2
 =\lambda_{\max}(G_{z,b})\|v\|_2^2.
\end{equation}
For unequal eigenvalues, equal-norm perturbations along the corresponding
eigenvectors have different quadratic costs. This establishes directional
sensitivity; the nonlinear pose energy additionally includes the Taylor
remainder above.
For a full action prefix, the Jacobians and weights are stacked over commands
and arms; $W$ absorbs command and arm averaging, position-coordinate
normalization, and the fixed modality scales $s_p,s_R$.
The result is local to a smooth rotation chart. The experimental
implementation evaluates nonlinear FK and the geodesic rotation angle directly.

This derivation identifies two sources of anisotropy: the denoising suffix and
the kinematic map. It does not require additive effects for a set of cached
blocks. Independent singleton costs are used as a computationally tractable
allocation surrogate; joint replay and anchor-centered corrections measure
deviations from that surrogate.

\paragraph{Fixed modality normalization.}
\label{app:pose-normalization}
For a three-dimensional rotation matrix $Q$, we compute its geodesic angle as
\begin{equation}
 \theta(Q)=\arccos\!\left(\operatorname{clip}
 \left(\frac{\operatorname{tr}Q-1}{2},-1,1\right)\right).
\end{equation}
Here $\operatorname{tr}$ denotes matrix trace and $\operatorname{clip}$ bounds
the argument to $[-1,1]$ for numerical stability. The resulting angle is in
radians. With $m$ equally weighted calibration episodes and eligible block set
$\mathcal B$, the fixed scale for each component $\nu\in\{p,R\}$ is
\begin{equation}
 s_\nu=\frac{1}{m|\mathcal B|}\sum_{e=1}^{m}\sum_{b\in\mathcal B}
 \frac{\sum_{z\in\mathcal Z_e}H_zD_z^\nu(\{b\})}
      {\sum_{z\in\mathcal Z_e}H_z}.
\end{equation}
The position denominator $6H_z$ averages three coordinates across two arms;
the rotation denominator $2H_z$ averages one squared angle per arm.
The policy predicts 32 commands and ordinarily executes 24; $H_z$ additionally
accounts for early termination. Unexecuted commands never enter the score.
Both scales remain fixed during whole-mask and pair replay, and no task-success
labels enter their calculation.

\paragraph{CVaR optimization.}
\label{app:cvar-program}
For episode cost $C_e(x)$ from Equation~\ref{eq:mip}, the exact-budget
compiler uses the standard empirical CVaR epigraph:
\begin{equation}
 \min_{x\in\mathcal X_B,\eta,u}\ \eta+\frac{1}{(1-\alpha)m}\sum_{e=1}^m u_e,
 \qquad u_e\ge C_e(x)-\eta,\quad u_e\ge0.
 \label{eq:cvar-epigraph}
\end{equation}
Here $\alpha=0.9$ is the risk level, $\eta\in\mathbb R$ is the optimized
tail threshold, and $u=(u_1,\ldots,u_m)$ collects nonnegative episode excess
costs. HiGHS solves this mixed-integer linear program. Its feasible set
$\mathcal X_B$ enforces exactly $B$ cached blocks and S1 initialization.
The objective averages the upper 10\% of empirical probability mass, including
fractional weight at the tail boundary when $(1-\alpha)m$ is not an integer.

\begin{samepage}
\subsection{Algorithm}
\label{app:algorithm}
\begin{algorithm}[H]
\caption{\method{}: offline compilation and online execution}
\label{alg:causalcache}
\small
\algrenewcommand{\algorithmicrequire}{\textbf{Input:}}
\algrenewcommand{\algorithmicensure}{\textbf{Output:}}
\begin{algorithmic}[1]
\Require Frozen policy, inverse action normalizer, robot FK, unlabeled Full
trajectories, budget $B$, risk level $\alpha$, and refinement variant (default: Exact Pair).
\Ensure Frozen mask $x^\star\in\mathcal X_B$ for deployment.
\Statex \textbf{Offline: measure, score, compile, and refine}
\State Save inputs $z$, initial noise, Full actions $A(z)$, residual traces, and lengths $H_z$.
\For{each saved input $z$ and eligible block $b=(s,l)\in\mathcal B$}
  \State $A_b(z)\gets$ replay the entire suffix after substituting $r_{s-1,l}$ for $r_{s,l}$.
  \State Store the signed action change $\delta_b(z)\gets A_b(z)-A(z)$.
\EndFor
\State Decode joint commands and apply FK to the first $H_z$ commands of each action.
\State Compute $D_z^p,D_z^R$; freeze scales $s_p,s_R$ from calibration singleton energies.
\State Aggregate normalized EE-Pose costs into $c_b(e)$ (Equation~\ref{eq:episodepose}).
\State $x^\star\gets$ solve the exact-budget CVaR program (Equation~\ref{eq:cvar-epigraph}).
\State $S\gets\{b:x_b^\star=1\}$; freeze eight endpoint-disjoint, budget-neutral swaps.
\State Replay $S$, its eight single swaps, and 28 compatible pairs on the same saved inputs.
\State Form candidate actions for the chosen variant (Section~\ref{sec:local-refinement}):
\Statex \hspace{\algorithmicindent} Conditional: measured anchor/singles; Additive: also predicted pair actions;
\Statex \hspace{\algorithmicindent} Exact Pair: also measured pair actions (Equation~\ref{eq:pairobjective}).
\State Score candidates using fixed pose scales, episode aggregation, and CVaR$_\alpha$.
\State $x^\star\gets$ best candidate mask; replay the selected complete mask.
\State Freeze $x^\star$; record coefficients, constraints, and solver gap.
\Statex \textbf{Online: execute the frozen matrix}
\For{each new action chunk}
  \State Initialize action noise and clear stored layer residuals $\bar r_l$.
  \For{$s=1,\ldots,N$}
    \State Form $h_{s,0}$ from the current noisy action and original denoising time $t_s$.
    \For{$l=0,\ldots,L-1$}
      \If{$x^\star_{s,l}=0$} \Comment{S1 always computes}
        \State $\bar r_l\gets F_l(h_{s,l},t_s,c)-h_{s,l}$ \Comment{compute and refresh}
      \EndIf
      \State $h_{s,l+1}\gets h_{s,l}+\bar r_l$ \Comment{reuse never refreshes the cache}
    \EndFor
    \State Advance the original scheduler using the prediction from $h_{s,L}$.
  \EndFor
  \State Execute the action prefix.
\EndFor
\end{algorithmic}
\end{algorithm}
\end{samepage}

\subsection{Conditional interaction diagnostics}
\label{app:interaction-diagnostics}
For the anchor $S$, single-swap sets $S_i,S_j$, and compatible joint set
$S_{ij}$ defined in Section~\ref{sec:local-refinement}, the conditional
single-swap effect and loss interaction on episode $e$ are
\begin{align}
 g_i(e)&=\ell_e(S_i)-\ell_e(S),\nonumber\\
 h_{ij}(e)&=\ell_e(S_{ij})-\ell_e(S_i)-\ell_e(S_j)+\ell_e(S).
 \label{eq:lossinteraction}
\end{align}
Negative $h_{ij}$ denotes compensation beyond loss additivity; positive values
denote interference. For example, if the anchor loss is $1.0$ and each swap
alone gives $0.9$, their loss-additive prediction is $0.8$. A measured joint
loss of $0.7$ gives $h_{ij}=-0.1$, whereas $0.95$ gives $h_{ij}=+0.15$:
the sign describes the difference from the prediction, not a negative pose
loss or improvement over the anchor. Both signs are retained.
To isolate non-additivity of
action propagation, let $\delta_i(z)=A^{S_i}(z)-A^S(z)$. For a compatible
swap subset $T$ with at most two swaps, define
\begin{align}
 E_{ij}(z)&=A^{S_{ij}}(z)-A^{S_i}(z)-A^{S_j}(z)+A^S(z),
 \label{eq:anchorinteraction}\\
 \widehat A_T(z)&=A^S(z)+\sum_{i\in T}\delta_i(z)
                         +\sum_{\{i,j\}\subseteq T}E_{ij}(z).
 \label{eq:pairobjective}
\end{align}
Measured $E_{ij}$ makes the reconstruction exact for up to two swaps.
Conditional selection restricts $|T|\le1$; Additive and Exact Pair allow
$|T|\le2$. Additive sets $E_{ij}=0$, recovering
Equation~\ref{eq:additive-action}, and scores the predicted actions through
inverse normalization and nonlinear FK. Exact Pair scores measured joint
actions, equivalently retaining $E_{ij}$. Every variant computes CVaR90 only
after evaluating and aggregating the resulting episode losses.
The action residual $E_{ij}$ measures propagation non-additivity; $h_{ij}$
also includes FK and pose-loss geometry. Consequently, the action-additive
prediction does not assume the loss-additive diagnostic $h_{ij}=0$.

\paragraph{EE-Pose boundary-refinement cost.}
\label{app:refinement-protocol}
For the compiled anchor $S$, enumerate legal swaps using the saved episode
surrogate $C_e(S)-c_a(e)+c_b(e)$. Rank proposals by its CVaR90, with mean loss
as a tie-breaker. Freeze four low-cost endpoint-disjoint swaps, then four more
that preferentially cover new restored-step/cached-step pairs. No new model
evaluation is required for proposal generation. Exact replay measures the
anchor, eight conditional single swaps, and 28 pairs: 37 matrices on each of
777 saved chunks, or 28,749 matrix--input queries per budget. All inputs come
from the same 40 calibration episodes. Component scales, initial noise, and
executed-prefix lengths remain fixed. Selection uses no rollout-success labels;
identical selected matrices share one closed-loop evaluation.
For each variant, candidates are ordered by episode CVaR90, then mean episode
loss, then fewer swaps, then fixed candidate indices. Conditional selection
considers the anchor and single swaps; Additive and Exact Pair also include
compatible two-swap candidates. CVaR is computed only after composing actions,
evaluating nonlinear FK, and aggregating each episode's executed-prefix errors.

\section{Conditional EE-Pose Refinement and Loss Interactions}
\label{app:ee-local-interactions}

Table~\ref{tab:ee-local-refinement} reports the updated five-run success
comparison. Here we report the supporting interaction analysis on the calibration data,
separately from those repeated success means. The B242 interaction mean
($+1.534$) in the main table comes from an independent-platform calculation;
Table~\ref{tab:ee-loss-interactions} covers the nine locally analyzed budgets.

\paragraph{Matched interventions.}
We analyze nine budgets using the 37-matrix design of
Section~\ref{sec:local-refinement}. Each anchor is independently compiled at its
budget. All candidates preserve that budget, protect only S1, and share the
same 40 calibration episodes, 777 saved inputs, and fixed modality scales.
We check exact cache counts, disjoint swap endpoints, and episode alignment
before computing Equation~\ref{eq:lossinteraction}.
The 28 pairs yield 1,120 pair--episode observations per budget; these share
episodes and are descriptive measurements, not 1,120 independent trials.

\paragraph{Compensation and interference.}
Table~\ref{tab:ee-loss-interactions} reports signed and absolute loss
interactions; $Q_{.9}(|h|)$ is the 90th percentile of absolute interaction.
For each pair we also compute
\begin{equation}
 \rho_{ij}=\frac{|\mathbb E_e[h_{ij}(e)]|}
 {|\mathbb E_e[g_i(e)]|+|\mathbb E_e[g_j(e)]|+10^{-12}}.
\end{equation}
The reported $\rho$ is the median over 28 pairs. Signed averages retain the
direction of the effect; absolute moments expose compensation and interference
that cancel across episodes. The zero-interaction reference is loss additivity,
not zero action error. Negative $h_{ij}$ means better than the additive
prediction, while improvement over the anchor depends on the complete loss.

\begin{table}[htbp]
\centering\small
\caption{\textbf{Loss interactions around EE-Pose anchors.}
Moments and sign fractions pool pair--episode observations; $\rho$ is the
median across pairs.}
\label{tab:ee-loss-interactions}
\begin{tabular}{lrrrrrr}
\toprule
Budget & $\mathbb E[h]$ & $\mathbb E[|h|]$ & $Q_{.9}(|h|)$ & $h>0$ (\%) & $\rho$ (\%) & Reversals (\%)\\
\midrule
B210 & -0.009 & 0.053 & 0.111 & 44.6 & 13.3 & 6.9\\
B220 & -0.006 & 0.057 & 0.122 & 47.0 & 11.9 & 7.9\\
B230 & -0.017 & 0.067 & 0.145 & 44.6 & 11.0 & 4.5\\
B239 & +1.089 & 1.247 & 2.658 & 74.6 & 20.7 & 17.7\\
B240 & +1.556 & 1.587 & 2.855 & 94.1 & 37.0 & 20.4\\
B241 & +1.877 & 2.153 & 3.724 & 90.2 & 37.4 & 16.1\\
B243 & +1.297 & 1.944 & 4.030 & 71.3 & 13.1 & 5.6\\
B245 & +1.158 & 2.088 & 5.353 & 60.2 & 6.5 & 4.0\\
B250 & +3.173 & 4.254 & 9.044 & 75.8 & 7.6 & 4.0\\
\bottomrule
\end{tabular}
\end{table}

At B210--B230, mean interactions are slightly negative while absolute
interactions remain measurable. At B239--B241, 74.6--94.1\% of observations
are positive, and median $\rho$ rises to 20.7--37.4\%.
This identifies distinct local regimes around the compiled anchors: mixed
compensation at practical reuse levels and predominantly interfering candidate
changes near the boundary. Budgets change both the anchor and its proposed
swaps; the table characterizes those neighborhoods rather than a controlled
budget-only intervention.

\paragraph{Interactions change the preferred combination.}
For each pair, compare
$\cvar_{0.9}[\ell_e(S_i)+\ell_e(S_j)-\ell_e(S)]$ with
$\cvar_{0.9}[\ell_e(S_{ij})]$. The reversal fraction in
Table~\ref{tab:ee-loss-interactions} counts opposite strict orderings among
the 378 comparisons between candidate pairs. At B220 the best loss-additive
pair and the best measured pair differ:
\begin{center}
\small
\begin{tabular}{lrr}
\toprule
Swap pair (zero-indexed) & Loss-additive CVaR90 & Measured CVaR90\\
\midrule
$(1,3)$ & \textbf{1.865} & 1.923\\
$(2,3)$ & 1.875 & \textbf{1.818}\\
\bottomrule
\end{tabular}
\end{center}
This is a selection-relevant interaction: direct joint measurement changes
which combination minimizes calibration risk. It is separate from the
action-additive control, which retains nonlinear FK and pose-loss geometry.

\section{Full-Benchmark Geometry Boundary}
\label{app:pose-frontier-audit}

The B230/B240/B242/B245/B250 full-benchmark evaluations use the same initial
states and instructions on all 50 tasks, released checkpoint, 40 calibration episodes, and exact-budget
residual executor. All matrices protect S1 only. Each policy is evaluated on
50 tasks, two scene conditions, and ten episodes per task-condition. These
are unrefined unary masks that isolate the scoring objective, not the refined
five-run operating points in Table~\ref{tab:repeated-frontier}. We verified that
each evaluated mask matches its specification and that paired runs share initial states.

\paragraph{Paired uncertainty.}
We resample tasks with replacement, keeping both methods paired, then resample
episodes within each selected task-condition. Tables~\ref{tab:pose-frontier-paired}
and~\ref{tab:pose-frontier-transfer} use 5,000 bootstrap draws and seed 270917.
Intervals are descriptive pointwise 95\% intervals without a multiple-budget
adjustment. Wins and losses denote episodes in which only EE-Pose or only MSE
succeeds, respectively. B240 has one shared matrix, not two independent runs.

Table~\ref{tab:pose-frontier-paired} focuses on B240--B250, the high-reuse
boundary. As a lower-reuse reference, B230 achieves 91.3\% with MSE and
91.1\% with EE-Pose: a $-0.2$-point difference, paired 95\% interval
$[-2.5,2.1]$, and 33 wins versus 35 losses.

\begin{table}[htbp]
\centering\small
\caption{\textbf{High-reuse objective frontier on all 50 tasks.}
Success (\%) and EE-Pose-minus-MSE differences with paired 95\% intervals (pp).}
\label{tab:pose-frontier-paired}
\begin{tabular}{lrrrrr}
\toprule
Budget & MSE & EE-Pose & Difference & 95\% interval & Wins / losses\\
\midrule
B240 & 90.9 & 90.9 & $0.0$ & $[0.0,0.0]$ & 0 / 0\\
B242 & 87.6 & 89.6 & $+2.0$ & $[-1.0,5.0]$ & 60 / 40\\
B245 & 72.1 & 77.7 & $+5.6$ & $[2.2,9.0]$ & 102 / 46\\
B250 & 31.2 & 19.9 & $-11.3$ & $[-16.2,-6.6]$ & 43 / 156\\
\bottomrule
\end{tabular}
\end{table}

At B245, EE-Pose gains 5.6 points with a paired interval above zero; the
smaller B242 gain has an interval spanning zero. At B250 (83.33\% reuse),
both policies collapse and MSE performs better. The measured frontier locates
the compression regime in which geometry-aware allocation preserves control.

\paragraph{Transfer beyond calibration tasks.}
Removing the four calibration task identities leaves 46 tasks and 920 episodes
per matrix (Table~\ref{tab:pose-frontier-transfer}). Full achieves 93.70\% on
this subset. At B245, EE-Pose gains 4.89 points over MSE, with paired interval
$[1.63,8.26]$. This subset measures transfer beyond the calibration tasks
within the same 50-task evaluation.

\begin{table}[htbp]
\centering\small
\caption{\textbf{Transfer to 46 calibration-disjoint tasks.}
Differences and 95\% intervals are EE-Pose minus MSE (pp).}
\label{tab:pose-frontier-transfer}
\begin{tabular}{lrrrr}
\toprule
Budget & MSE (\%) & EE-Pose (\%) & Difference (pp) & 95\% interval (pp)\\
\midrule
B230 & 92.72 & 93.04 & $+0.33$ & $[-1.63,2.50]$\\
B240 & 92.61 & 92.61 & $0.00$ & $[0.00,0.00]$\\
B242 & 89.46 & 91.74 & $+2.28$ & $[-0.54,5.22]$\\
B245 & 74.89 & 79.78 & $+4.89$ & $[1.63,8.26]$\\
B250 & 32.07 & 21.20 & $-10.87$ & $[-15.65,-6.20]$\\
\bottomrule
\end{tabular}
\end{table}

\begin{figure}[t]
\centering
\includegraphics[width=\linewidth]{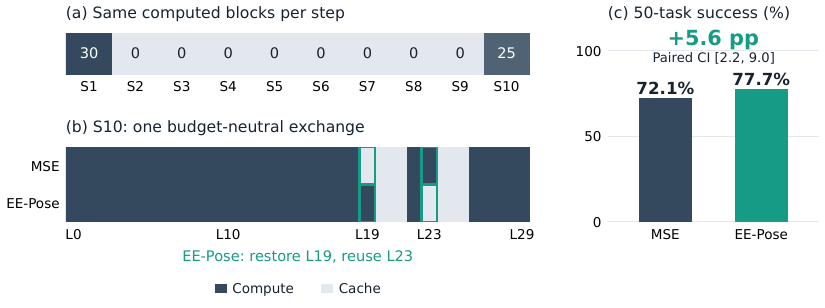}
\caption{\textbf{Budget-neutral layer exchange at B245.}
\textbf{(a)} Identical step quotas.
\textbf{(b)} S10 L19/L23 exchange (teal); dark computes, light reuses.
\textbf{(c)} Success on all 50 tasks and paired 95\% interval for EE-Pose minus MSE.}
\label{fig:layer-exchange}
\end{figure}

\paragraph{Exact matrix differences.}
Both B242 masks compute $[30,0,0,0,0,0,0,0,0,28]$ blocks across S1--S10;
both B245 masks compute $[30,0,0,0,0,0,0,0,0,25]$.
At B242, MSE caches S10 layers $\{20,21\}$ and EE-Pose caches $\{21,25\}$;
241 cached blocks are shared. At B245, MSE caches S10 layers
$\{19,20,21,24,25\}$ and EE-Pose caches $\{20,21,23,24,25\}$;
244 cached blocks are shared. All layer indices are zero-based. Each comparison
therefore isolates one budget-neutral layer exchange under the same temporal
profile. Its measured effect belongs to the exchange in that matrix context,
rather than to either layer in isolation.
Figure~\ref{fig:layer-exchange} visualizes the B245 exchange.

\section{Performance Protocols and Timing Replication}
\label{app:repeated-frontier}

Table~\ref{tab:repeated-frontier} reports five-run success means for the core
operating points; the added LocalCos and TeaCache rows
use their supplied full-benchmark aggregates. Module and complete-call latency
are measured separately. The paired intervals in
Appendix~\ref{app:pose-frontier-audit} belong to its unrefined objective ablation.

\paragraph{Additional frontier points.}
Figure~\ref{fig:action-dit-pareto} adds BAC and TeaCache settings beyond
Table~\ref{tab:repeated-frontier} to trace each baseline's trade-off
(Table~\ref{tab:frontier-points}). BAC S3/BUA5 is the best S3 schedule on the
development tasks. The TeaCache thresholds span five to two computed
denoising steps per action chunk. Added rows use the same checkpoint, tasks,
initial states, and five policy noise seeds as Table~\ref{tab:repeated-frontier},
so every row is a paired five-run mean.

\begin{table}[htbp]
\centering\small
\caption{\textbf{BAC and TeaCache operating points in
Figure~\ref{fig:action-dit-pareto}.} Steps: mean computed denoising steps per
chunk. Runs: full-benchmark evaluations (1,000 episodes each) with the policy noise
seeds of Table~\ref{tab:repeated-frontier}; ``Tab.~1'' marks rows from Table~\ref{tab:repeated-frontier}. Added-row latency is from a separate
timing session rescaled to Full${}={}$330.9\,ms; the 2.4-step row is interpolated
from computed block counts.}
\label{tab:frontier-points}
\begin{tabular}{llrrrr}
\toprule
Method & Setting & Runs & Success (\%) & DiT (ms) & Speedup \\
\midrule
BAC & S4/BUA0 & Tab.~1 & 91.4 & 140.8 & 2.35$\times$ \\
    & S3/BUA5 & 5 & 22.0 & 113.5 & 2.92$\times$ \\
    & S2/BUA5 & 5 & 14.4 & 78.4 & 4.22$\times$ \\
\midrule
TeaCache & 5.1 steps & 5 & 91.4 & 168.3 & 1.97$\times$ \\
    & 4.0 steps & 5 & 91.4 & 135.5 & 2.44$\times$ \\
    & 3.0 steps & Tab.~1 & 90.3 & 101.0 & 3.28$\times$ \\
    & 2.4 steps & 5 & 74.5 & 82.8 & 4.00$\times$ \\
    & 2.0 steps & 5 & 65.9 & 68.6 & 4.82$\times$ \\
\bottomrule
\end{tabular}
\end{table}

\paragraph{Independent paired timing replication.}
We additionally time 200 fixed inputs, balanced across clean and randomized
scenes, on a single RTX 4090. Full and cached calls receive identical
conditioning and initial noise, and execution order alternates. Three serial
repeats run without concurrent GPU evaluation. This study measures the frozen
EE-Pose unary B230 matrix from the paired objective comparison, which obtains
91.1\% success in that evaluation. Its Action-DiT speedup ranges from
3.807$\times$ to 3.809$\times$; complete-call speedup ranges from
2.809$\times$ to 2.811$\times$. The independently compiled MSE B230 matrix
has the same rounded speedups.

\begin{table}[htbp]
\centering\small
\caption{\textbf{Independent B230 timing replication.}
Mean CUDA-event latency (ms); complete calls exclude simulation and rendering.}
\label{tab:action-dit-timing}
\begin{tabular}{lrrrr}
\toprule
Component & Full (ms) & Cached (ms) & Reduction & Speedup\\
\midrule
Other policy computation & 48.63 & 48.75 & $-0.2$\% & 1.00$\times$\\
Action-DiT & 337.18 & 88.55 & \textbf{73.7\%} & \textbf{3.81$\times$}\\
Complete policy call & 385.82 & 137.30 & \textbf{64.4\%} & \textbf{2.81$\times$}\\
\bottomrule
\end{tabular}
\end{table}

\subsection{Offline calibration cost and amortization}
\label{app:calibration-cost}

\begin{table}[htbp]
\centering\small
\setlength{\tabcolsep}{4pt}
\caption{\textbf{Parallel-optimized preparation time and amortization.}}
\label{tab:calibration-cost}
\begin{tabular}{lrrr}
\toprule
Configuration & \shortstack{Total wall\\(min)} &
\shortstack{Refinement\\increment (min)} &
\shortstack{Wall-time\\break-even calls}\\
\midrule
Singleton & 23.9 & --- & 5,701\\
Singleton + Conditional & 24.8 & 0.9 & 5,908\\
Singleton + Exact Pair & 26.3 & 2.5 & 6,264\\
\bottomrule
\end{tabular}
\end{table}

Table~\ref{tab:calibration-cost} covers eight episodes, 233 chunks, and 270
singleton candidates at B230, applying the reported fivefold parallel speedup
to end-to-end preparation from Full-rollout collection through compilation
and refinement, excluding inference benchmarking. For a fixed policy, robot,
and sampling schedule, the singleton measurements are reused across budgets; only
allocation and anchor-dependent refinement are rerun. Exact Pair adds
2.5 minutes (10.4\%) without introducing online optimization. Break-even is
$\lceil T_{\mathrm{prep}}/\Delta t\rceil$, where $T_{\mathrm{prep}}$ is optimized
preparation wall time and $\Delta t>0$ is the paired Full-minus-cached
complete-policy wall-clock latency saving, both in seconds. Counts use
unrounded timings from three paired repeats on 200 fixed inputs per mask
on one isolated RTX 4090. Each count refers to action-chunk inference calls,
amortizable across tasks and episodes, rather than individual robot actions
or reductions in physical task duration.

\section{Additional Evaluation Settings}
\label{app:evaluation-settings}

\subsection{Simulation controls}

\paragraph{Calibration and hard-panel selection.}
The four RoboTwin2 calibration tasks are moving a stapler to a pad, opening a
microwave, stacking three bowls, and handing over a block. Each contributes
five episodes under each of the clean and randomized conditions, using the first
five valid fresh-seed initializations without success filtering. The panel of six
hardest tasks is selected by the lowest historical Full-policy success averaged across
both conditions, excluding these four tasks and breaking ties alphabetically.
It comprises hanging mug, turning a switch, placing a can in a basket, picking
diverse bottles, putting bottles in a dustbin, and placing a mouse pad. Selection
precedes objective comparisons and does not use relative cache-selector results.
Action-MSE averages squared differences over all 14 model-normalized action
channels (12 arm joints and two grippers). TCP position compares the two
end-effector positions after inverse normalization and FK, excluding orientation
and gripper aperture.

\paragraph{Selector definitions.}
Uniform refreshes all submodules at S1/S4/S7/S10. TeaCache uses accumulated
predicted feature change; it always computes S1 and computes S10 only when
triggered, without a forced terminal refresh. Native-parameter BAC assigns submodule schedules
with ACS and applies BUA; S4/BUA0 is the operating point in the main frontier.
Here S denotes the pre-BUA
number of refreshes per submodule, not a denoising-step position.
Low NFE=6 computes every retained step and has zero cache reuse.
LocalCos scores adjacent-step residual similarity; its B120/B150/B180 operating
points in Table~\ref{tab:repeated-frontier} retain the original four-step reuse cap.

\paragraph{Ablation settings.}
The independent suffix comparison in Section~\ref{sec:suffix-results} uses
action-space Causal Unary without task-space scoring or refinement; both
selectors protect S1 only, without a consecutive-reuse cap.
The primary \method{} frontier also protects only S1. Its refinement compares
the anchor with Conditional and Exact Pair selection.
Objective ablations fix the calibration set and solver while changing discrepancy
coefficients; risk ablations additionally vary mean versus CVaR90.
Table~\ref{tab:pose-multibudget} reports a repeated six-task evaluation over
$B\in\{220,230,240,242,245\}$ with two runs per budget. Its four objectives use
CVaR90, CVaR90, Mean, and CVaR90, respectively; the final Mean row instead
equally averages success across the six tasks. Identical masks share one
evaluation; paired rollouts share initial states, instructions, and
saved RNG state.

\paragraph{Replay and executor checks.}
Each record identifies its task, scene condition, episode, observation step,
initial noise, matrix, and signed action delta. Full-reference telemetry defines
the executed prefix: scores neither cross episode boundaries nor include
unexecuted predictions. The official inverse normalizer recovers joint commands
before URDF FK; TCP frames, root rotation, and end-effector offsets are checked
against simulator observations. Residuals are reset per action chunk and updated
only by real block evaluations, never by reuse. Every evaluated static matrix
realizes exactly $B$ cached blocks per chunk with zero fallback.

\subsection{SO-101 configuration}
\label{app:so101-settings}

\paragraph{Task-specific data and policies.}
The datasets are stored in LeRobot format. Sequential pick-and-place uses
\texttt{ICLR/Grab\_3C} with prompt ``Grab the Cube''; oriented T placement uses
\texttt{ICLR/T\_3C} with ``Grab the T''; blue-on-red stacking uses
\texttt{ICLR/Stack\_3C} with ``Stack the cube''.
The task definitions in Section~\ref{sec:real-world} specify the required order,
orientation, and stacking relation beyond these short prompts.
For sequential pick-and-place (Pick-place in the tables), success requires
grasping and placing the blue cube inside the box, followed by grasping and
placing the red cube inside the box. The trained prompt remains unchanged.
All three policies start from \texttt{lerobot/smolvla\_base}, use 20,000 training
steps and batch size 32, and save checkpoints every 2,000 steps. Evaluation
loads the task-specific \texttt{checkpoints/last/pretrained\_model} directory.
W\&B logging and Hub uploads are disabled in the supplied configuration.

\paragraph{Camera and robot configuration.}
LeRobot uses \texttt{so101\_follower} on \texttt{/dev/ttyACM0}.
The training rename map sends the image fields \texttt{front}, \texttt{wrist},
and \texttt{side} to \texttt{camera1}, \texttt{camera2}, and \texttt{camera3},
respectively. All cameras use the OpenCV backend at $640\times480$ and 30 FPS:
\begin{center}
\small
\begin{tabular}{llrl}
\toprule
Policy input & Dataset image field & Device index & Capture format\\
\midrule
\texttt{camera1} & \texttt{front} & 0 & YUYV\\
\texttt{camera2} & \texttt{wrist} & 4 & MJPG\\
\texttt{camera3} & \texttt{side} & 2 & YUYV\\
\bottomrule
\end{tabular}
\end{center}

\paragraph{Rollout configuration.}
Each of the three tasks comprises 50 physical trials for each of Full,
EE-Pose B40/B60/B80/B90, and Action-MSE B40/B60/B80/B90, totaling 1,350 trials;
each configuration adds 30 trials to the original 20 under the same protocol.
In that order, success counts are 41, 41, 38, 36, 33, 36, 35, 32, and 31 for pick-and-place;
41, 41, 38, 37, 35, 36, 35, 33, and 31 for T placement; and
39, 38, 36, 35, 32, 34, 32, 30, and 27 for stacking.
The pooled EE-Pose versus Action-MSE comparison uses a Newcombe interval for the
difference in success rates and a Cochran--Mantel--Haenszel test stratified by task and budget.
Table~\ref{tab:so101-success} reports percentages and their
equal-weight three-task mean.
The recorder configuration uses live visualization, a 1,200-second episode
recording limit, and a 30-second reset interval.
The 1,200-second setting is a recording limit, not a measured
task-completion time. Evaluation records remain local, with Hub uploads disabled.
The three SmolVLA checkpoints use ten denoising steps, sixteen action-expert
layers, and a 50-action chunk and execution horizon. Thus $B\in\{40,60,80,90\}$
corresponds to 25\%, 37.5\%, 50\%, and 56.25\% reuse out of 160 blocks, respectively;
the Fast-WAM $10\times30$ grid is specific to simulation.
For single-arm EE-Pose scoring, Equations~\ref{eq:tcpmetric}--\ref{eq:eerotation}
average over one end effector, so the position and orientation denominators
become $3H_z$ and $H_z$, respectively, using the SO-101 kinematic map.

\paragraph{Calibration.}
Each task uses eight demonstration episodes, with three evenly spaced queries
per episode, and four disjoint episodes for held-out action-error evaluation.
All 144 blocks outside the protected first step receive singleton interventions
under identical inputs and noise. Scores use the configured 50-action execution
horizon, capped at the demonstration episode boundary. EE-Pose applies SO-101
forward kinematics to de-normalized joint commands; its position and rotation
scales are fixed using calibration data. Action-MSE includes all six normalized
action channels, including the gripper. The compiler minimizes empirical
CVaR$_{90}$ of episode-averaged additive costs at an exact budget, without a
maximum reuse streak or a terminal-step protection constraint. With eight
equally weighted episodes, empirical CVaR$_{90}$ equals the maximum episode
cost. These masks use singleton compilation without pair refinement, and
remain task-specific; the held-out split evaluates cache calibration rather
than policy-training generalization.

\begin{figure}[tbp]
\centering
\includegraphics[width=\linewidth]{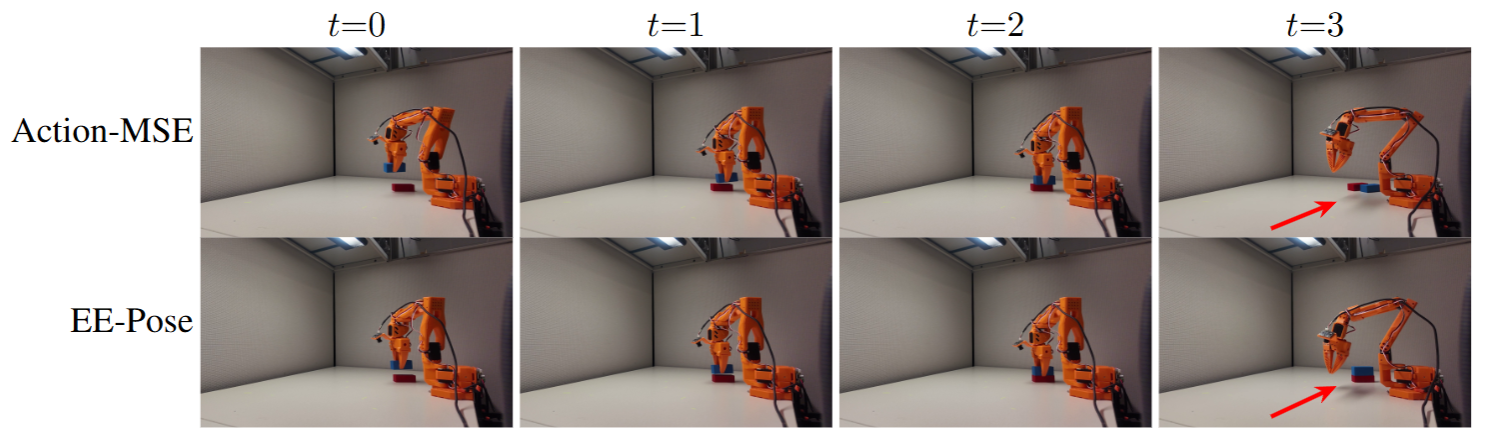}
\caption{\textbf{Qualitative stacking comparison on SO-101 with SmolVLA.}
Red arrows highlight the post-release outcomes: Action-MSE (top) leaves the
blue cube beside the red cube, whereas EE-Pose (bottom) stacks it on top.}
\label{fig:so101-stacking-case}
\end{figure}

\paragraph{Timing.}
For each checkpoint, a fixed observation and initial noise are reused across
Full and both objectives at B40/B80 on one RTX 3090 at batch size one.
B60 and B90 each use a separate timing batch with its own paired Full reference.
We discard two
warm-up rounds and average ten interleaved rounds, reversing method order on
alternating rounds. Wall-clock timing is bracketed by CUDA synchronization.
Action-expert timing excludes visual--language--state prefix construction;
complete-model timing includes it. Both exclude action/observation
preprocessing and postprocessing, camera capture, motor I/O, and physical
task execution. Table~\ref{tab:so101-timing-detail} reports per-task measurements;
aggregate speedups are ratios of the equally weighted task means.
The paired Full averages (expert/model) are 224.5/277.9\,ms for B60 and
225.6/279.0\,ms for B90; Table~\ref{tab:so101-success} uses these paired references.

\begin{table}[t]
\centering\small
\setlength{\tabcolsep}{5pt}
\caption{\textbf{Per-task SmolVLA latency (ms).}
Expert: action-expert denoising; Model: complete model inference.}
\label{tab:so101-timing-detail}
\begin{tabular}{@{}lrrrrrr@{}}
\toprule
& \multicolumn{2}{c}{Pick-place} & \multicolumn{2}{c}{T placement} & \multicolumn{2}{c}{Stacking}\\
\cmidrule(lr){2-3}\cmidrule(lr){4-5}\cmidrule(l){6-7}
Configuration & Expert & Model & Expert & Model & Expert & Model\\
\midrule
Full & 222.2 & 272.9 & 221.3 & 279.5 & 223.5 & 275.8\\
\midrule
Action-MSE B40 & 170.4 & 222.5 & 174.9 & 226.4 & 173.3 & 230.3\\
Action-MSE B80 & 119.2 & 172.8 & 121.7 & 176.5 & 120.7 & 176.4\\
\midrule
EE-Pose B40 & 173.9 & 224.8 & 176.7 & 231.2 & 171.2 & 226.8\\
EE-Pose B80 & 121.0 & 175.0 & 123.4 & 176.8 & 120.5 & 175.2\\
\midrule
Full (B60 batch) & 221.5 & 276.3 & 226.8 & 279.9 & 225.2 & 277.5\\
Action-MSE B60 & 149.7 & 202.6 & 148.8 & 205.4 & 148.3 & 201.9\\
EE-Pose B60 & 147.9 & 201.2 & 153.7 & 208.4 & 151.9 & 203.8\\
\midrule
Full (B90 batch) & 227.1 & 279.0 & 222.7 & 278.4 & 226.9 & 279.7\\
Action-MSE B90 & 106.6 & 162.9 & 109.9 & 162.9 & 110.5 & 165.8\\
EE-Pose B90 & 108.7 & 164.5 & 109.5 & 170.1 & 109.3 & 164.1\\
\bottomrule
\end{tabular}
\end{table}

\clearpage
\section{Diffusion Policy on Franka Kitchen}
\label{app:dp-kitchen}

\noindent
\begin{minipage}[t]{0.52\linewidth}
\vspace{0pt}
\textbf{Setting.}
We apply \method{} to the released Diffusion Policy transformer~\citep{chi2023diffusion} on
Franka Kitchen~\citep{gupta2019relay} in BAC's evaluation setting~\citep{ji2025bac}: 100 DDPM
steps through eight decoder layers, i.e., 800 step--layer blocks. We report p4, BAC's Kitchen
metric: the fraction of episodes that complete four subtasks. All configurations share the
same 50 test initial conditions and five noise seeds (250 paired episodes each); calibration
uses disjoint environment seeds. BAC uses its official implementation and schedule pipeline.
Compute is the executed fraction of decoder computation; latency is the median
\texttt{predict\_action} time on one RTX 4090.

\smallskip\textbf{Results.}
Full reaches 98.0\% p4. \method{} stays within two points of Full down to 7.5\% decoder
compute (B740: 97.6\%), cutting median policy latency from 646.4 to 139.6\,ms
(4.6$\times$). BAC stays within two points only down to 21.6\% ($\mathcal{S}{=}15$) and
falls to 64.4\% at 12.1\% and 0\% at 8.8\%. TeaCache needs 30.2\% and falls to 70.8\% at
16.7\%. At 12\% compute, \method{} exceeds BAC by 32.0 points (96.4\% versus 64.4\%;
Figure~\ref{fig:dp-kitchen-pareto}, Table~\ref{tab:dp-kitchen}).
\end{minipage}\hfill
\begin{minipage}[t]{0.45\linewidth}
\vspace{0pt}
\centering
\includegraphics[width=\linewidth]{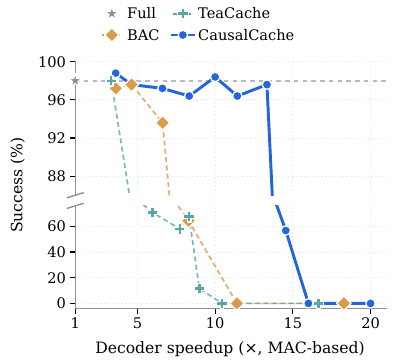}
\makeatletter\def\@captype{figure}\makeatother
\caption{\textbf{Franka Kitchen Pareto frontier.} p4 versus decoder speedup
(inverse compute fraction), mean over five seeds.}
\label{fig:dp-kitchen-pareto}
\end{minipage}
\par\medskip

\noindent
\begin{minipage}{\linewidth}
\centering\small
\setlength{\tabcolsep}{3.5pt}
\renewcommand{\arraystretch}{0.95}
\makeatletter\def\@captype{table}\makeatother
\caption{\textbf{Franka Kitchen p4 (\%), all evaluated points.} Mean $\pm$ s.e.m.\ over
five seeds; compute is the executed fraction of decoder computation. \method{} budgets
count cached blocks out of 800. The TeaCache port evaluates the decoder on the whole batch,
so its latency is not comparable.}
\label{tab:dp-kitchen}
\begin{minipage}[t]{0.495\linewidth}\centering
\begin{tabular}[t]{lrrr}
\toprule
Setting & Comp.\,(\%) & p4 (\%) & Lat.\,(ms) \\
\midrule
\multicolumn{4}{l}{\textit{BAC}} \\
$\mathcal{S}{=}20$, BUA5 & 27.7 & 97.2 $\pm$ 1.0 & 260.3 \\
$\mathcal{S}{=}15$, BUA5 & 21.6 & 97.6 $\pm$ 0.4 & 223.0 \\
$\mathcal{S}{=}10$, BUA5 & 15.1 & 93.6 $\pm$ 1.7 & 184.8 \\
$\mathcal{S}{=}7$, BUA5  & 12.1 & 64.4 $\pm$ 2.6 & 163.6 \\
$\mathcal{S}{=}5$, BUA5  & 8.8  & 0.0 $\pm$ 0.0 & 152.5 \\
$\mathcal{S}{=}3$, BUA5  & 5.5  & 0.0 $\pm$ 0.0 & 129.8 \\
\midrule
\multicolumn{4}{l}{\textit{TeaCache}} \\
$\delta{=}0.4$ & 30.2 & 98.0 $\pm$ 0.6 & -- \\
$\delta{=}0.8$ & 16.7 & 70.8 $\pm$ 1.6 & -- \\
$\delta{=}1.1$ & 12.9 & 58.0 $\pm$ 2.8 & -- \\
$\delta{=}1.2$ & 12.0 & 67.6 $\pm$ 2.6 & -- \\
$\delta{=}1.3$ & 11.1 & 11.6 $\pm$ 1.0 & -- \\
$\delta{=}1.6$ & 9.6  & 0.0 $\pm$ 0.0 & -- \\
$\delta{=}3.2$ & 6.0  & 0.0 $\pm$ 0.0 & -- \\
\bottomrule
\end{tabular}
\end{minipage}\hfill
\begin{minipage}[t]{0.495\linewidth}\centering
\begin{tabular}[t]{lrrr}
\toprule
Setting & Comp.\,(\%) & p4 (\%) & Lat.\,(ms) \\
\midrule
\multicolumn{4}{l}{\textit{Full}} \\
100 steps & 100.0 & 98.0 $\pm$ 1.0 & 646.4 \\
\midrule
\multicolumn{4}{l}{\method{}} \\
B578 & 27.8 & 98.8 $\pm$ 0.5 & 255.5 \\
B627 & 21.6 & 97.6 $\pm$ 1.0 & 228.0 \\
B679 & 15.1 & 97.2 $\pm$ 2.0 & 170.6 \\
B704 & 12.0 & 96.4 $\pm$ 1.2 & 145.7 \\
B720 & 10.0 & 98.4 $\pm$ 0.7 & 154.8 \\
B730 & 8.8  & 96.4 $\pm$ 1.2 & 145.9 \\
B740 & 7.5  & 97.6 $\pm$ 1.2 & 139.6 \\
B745 & 6.9  & 56.8 $\pm$ 1.6 & 122.0 \\
B750 & 6.3  & 0.0 $\pm$ 0.0 & 117.7 \\
B756 & 5.5  & 0.0 $\pm$ 0.0 & 121.9 \\
B760 & 5.0  & 0.0 $\pm$ 0.0 & 117.3 \\
\bottomrule
\end{tabular}
\end{minipage}
\end{minipage}

\end{document}